\clearpage
\documentclass[10pt,twocolumn,letterpaper]{article}

\usepackage{cvpr}              

\usepackage{colortbl}
\newcommand{\lightrule}{\arrayrulecolor{black!10}\specialrule{0.2pt}{1.5pt}{1.5pt}\arrayrulecolor{black}}
\AtBeginDocument{\providecommand{\oc}{}\renewcommand{\oc}{\cellcolor{blue!5}}}

\definecolor{cvprblue}{rgb}{0.21,0.49,0.74}
\usepackage[pagebackref,breaklinks,colorlinks,allcolors=cvprblue]{hyperref}
\usepackage{chapterbib}
\usepackage{algorithm}
\usepackage{algpseudocode}
\algrenewcommand{\algorithmiccomment}[1]{\hfill #1}
\newcommand{\ours}{\textit{Re-Aim}\xspace}

\def\confName{CVPR}
\def\confYear{2027}

\title{Re-Aim: Correcting Trajectory Drift in Frozen Video World Models}

\author{
Alican Kara\"omer$^{1}$ \quad
Yordanka Velikova$^{1,4}$ \quad
Liming Kuang$^{1,4}$ \quad
Luca Collorone$^{1,4}$ \\
Sarah Parisot$^{2}$ \quad
Mert Kiray$^{1,4}$ \quad
Weihang Li$^{1,4}$ \quad
HyunJun Jung$^{3,\dagger}$ \quad
Benjamin Busam$^{1,4}$ \\[4pt]
$^{1}$Technical University of Munich, Germany \\
$^{2}$Microsoft, United Kingdom \\
$^{3}$LG Corporation, South Korea \\
$^{4}$Munich Center for Machine Learning (MCML), Germany \\
{\tt\small $^{\dagger}$ corresponding author}
\vspace{-1cm}
}

\begin{document}
\twocolumn[{%
\renewcommand\twocolumn[1][]{#1}%
\maketitle
\begin{center}
  \centering
  \includegraphics[width=\linewidth]{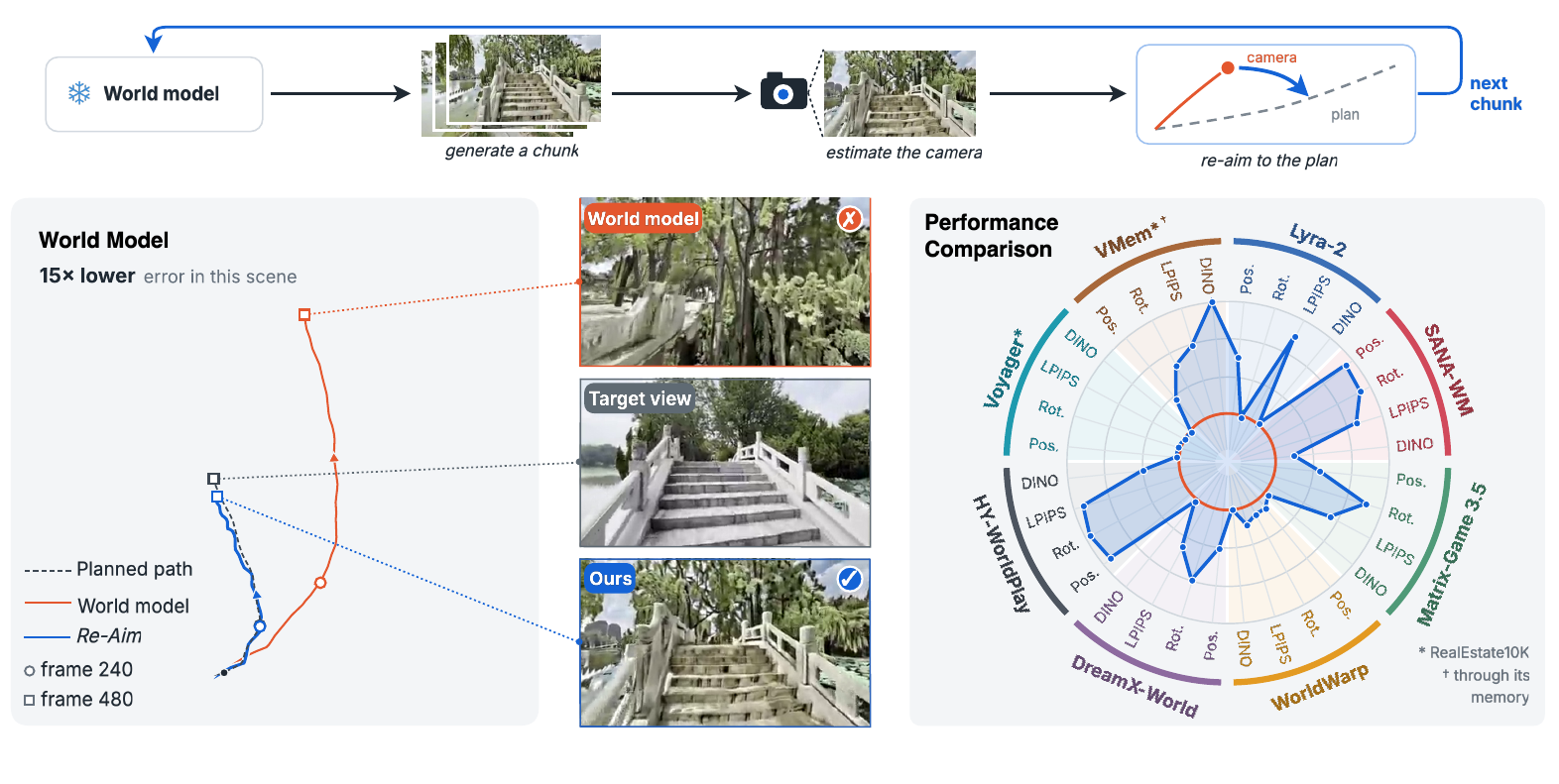}
  \captionof{figure}{\textbf{Re-Aim keeps a world model on its path, with no training.} \emph{Top:} \ours measures the camera in the generated frames and steers the next commands back towards the plan. \emph{Left:} World models drift when commanded to follow a trajectory; with \ours, it stays on the path and shows the requested view. \emph{Right:} we use \ours on eight released models. Each spoke is one metric of one model; its radius is the log of the improvement over the world model alone (orange ring), scaled per metric. $*$: RealEstate10K. $\dagger$: feedback through the model's memory.
  }
  \label{fig:teaser}
\end{center}
\vspace{0.6em}
}]

\ifdefined\nohero\else
\begin{figure*}[!t]
  \centering
  \includegraphics[width=\linewidth]{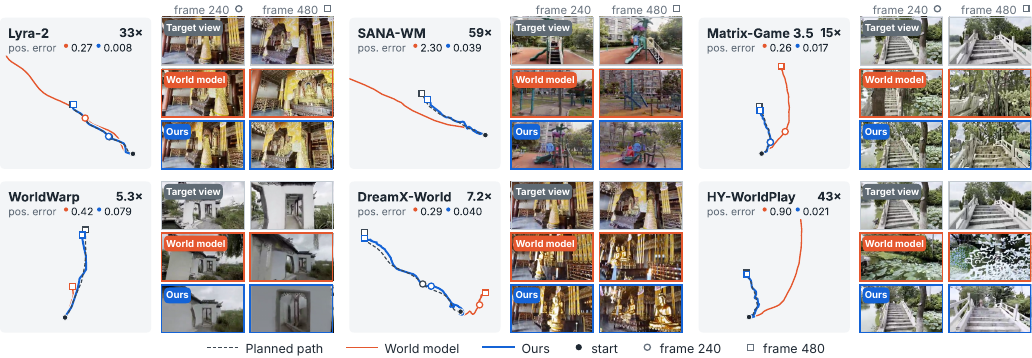}
          \caption{\textbf{Camera feedback improves trajectory tracking in video world models.} For each model, we compare the planned camera trajectory (dashed), the trajectory estimated from the original generated video (orange), and the trajectory estimated from the video generated with \ours (blue). Labels report mean position errors and their reduction factors. The corresponding generated frames are compared with recorded reference views at the planned camera poses.}

  \label{fig:hero}
\end{figure*}
\fi

\begin{abstract}

Camera-controlled video world models enable long-horizon scene exploration, yet their realized camera trajectories can drift substantially from the commanded ones. Standard trajectory alignment can obscure this drift, masking $75$--$95\%$ of the position error across six released models. We introduce \ours, a training-free, plug-and-play closed-loop controller that corrects camera drift in frozen world models. After each generated chunk, \ours estimates the realized camera pose from generated frames and re-aims subsequent commands towards the planned trajectory. An online motion-response gain further compensates for generators that move farther than commanded. Evaluated with an independent pose estimator and recorded reference views, \ours reduces position error across all eight tested models, by $3$--$18\times$ on five of them, while generally improving viewpoint agreement. These results establish closed-loop camera feedback as an effective and broadly applicable approach to improving controllability in video world models.
\end{abstract}

\begingroup
\makeatletter
\renewcommand{\@makefnmark}{}
\makeatother
\footnotetext[1]{Project page: 
\url{https://alicaank.github.io/Re-Aim/}.}
\endgroup

\section{Introduction}
\label{sec:intro}

\begin{figure*}[t!]
  \centering
  \includegraphics[width=\linewidth]{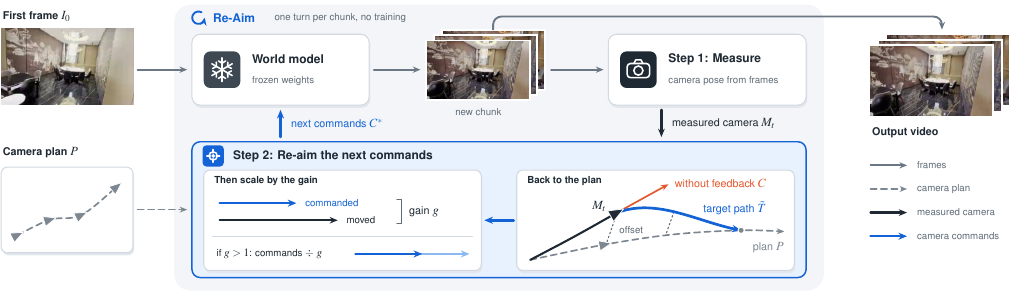}
  \caption{\textbf{Overview of the \ours camera-feedback pipeline.} \emph{Top:} After each generated chunk, \ours estimates the camera pose $M_t$ from the generated frames (Step 1) and corrects the camera commands $C^*$ for the next chunk (Step 2). \emph{Bottom right:} Without feedback, the commands follow the planned trajectory $P$ even when the estimated camera trajectory deviates from it. \ours constructs a target path $\tilde T$ that returns to the plan over the next chunk. \emph{Bottom left:} When the generator moves farther than commanded, the estimated translation gain $g>1$ scales down the commanded motion to reduce overshoot.}

  \label{fig:pipeline}
\end{figure*}

Camera-controlled video world models turn a single image into an explorable scene: given a camera trajectory, they generate the video that a camera moving along it would record~\cite{wan2025,worldplay2025,sanawm2026,lyra2_2026}. Long videos are generated autoregressively, chunk by chunk, requiring the model to preserve scene consistency while following the planned trajectory.

Recent work has focused on maintaining scene consistency during long rollouts~\cite{lyra2_2026,worldplay2025,gen3c2025,latentspatialmemory2026}, but accurately following commanded camera trajectories remains challenging. In open-loop generation, subsequent camera commands are issued without verifying the camera motion implied by previously generated frames. Across eight publicly available world models, we find substantial deviations between the commanded and estimated camera trajectories (Fig.~\ref{fig:hero}). Common evaluation protocols~\cite{cameractrl2024,worldscore2025} can obscure these deviations by fitting the scale or aligning the estimated trajectory to the plan, reducing the reported position error by $75$--$95\%$.

These trajectory deviations also affect the generated views: larger camera errors are associated with poorer agreement between generated frames and recorded reference views at the planned poses. Correcting these deviations therefore requires adjusting camera commands during generation.

Inspired by visual servoing~\cite{chaumette2006visualservo}, we introduce \ours, a training-free, plug-and-play closed-loop controller for frozen video world models (Fig.~\ref{fig:teaser}). After each generated chunk, \ours uses a geometry model~\cite{da3_2025} to estimate the camera pose from the generated frames and constructs a return path towards the planned trajectory. It then computes the required relative motion and uses it to correct the camera commands for the next chunk. Since some generators move farther than commanded, \ours also applies motion gain compensation: it estimates the motion-response gain online from previous chunks and scales down corrections to reduce overshoot. Because \ours relies on generated frames and camera inputs, it can be applied to different autoregressive camera-conditioned world models without retraining or parameter tuning.
We evaluate our method on eight publicly available world models, six on DL3DV and two with an explicit memory on RealEstate10K. Without any retraining, \ours reduces the position error on all eight models, by up
to $18\times$, and the generated frames move closer to the recorded views.

\noindent Our contributions are threefold:
\begin{itemize}
    \item \textbf{Closing the loop with \ours.}
    We introduce training-free camera feedback that estimates camera poses from generated frames, corrects subsequent camera commands towards the planned trajectory, and applies motion gain compensation to reduce overshoot.

    \item \textbf{Transfer to frozen world models.}
    We demonstrate improved camera accuracy across eight publicly available models without retraining, validated through independent pose estimation and comparisons with recorded reference views.

    \item \textbf{Identifying hidden camera drift.}
    We reveal substantial deviations between commanded and generated camera trajectories and show that common trajectory-alignment procedures conceal much of this error.
\end{itemize}

\section{Related Work}
\label{sec:related}

\textbf{Camera-Controlled World Models.}
Camera-controlled generators condition on poses or rays~\cite{cameractrl2024,ac3d2025,motionctrl2024}, rendered geometry~\cite{viewcrafter2024,gen3c2025}, or video completion~\cite{framecrafter2026}. These mechanisms specify the requested viewpoint but do not themselves correct deviations during rollout.
Translation commands use either \emph{metric} or \emph{relative} units.
Metric-scale models use depth-calibrated training poses~\cite{realcami2v2025,cameractrl2,ac3d2025} or explicitly target metric camera control~\cite{geostream2026,sanawm2026}.
Relative-scale models express motion in normalized trajectory units~\cite{cameractrl2024,motionctrl2024,zhou2018stereo}, use poses with scene-dependent scale~\cite{worldplay2025}, or tie translation to input-image depth~\cite{viewcrafter2024,gen3c2025,lyra2_2026,worldwarp}.
In either case, faithful camera control requires matching the requested motion in the specified units.
Training-free approaches intervene at different stages: CamTrol~\cite{camtrol2024} and WorldForge~\cite{worldforge2026} guide denoising with warped views, World in World~\cite{worldinworld2026} injects camera-labelled states into attention, and ParaScale~\cite{parascale2026} calibrates trajectory scale before generation. \ours instead revises subsequent commands using poses estimated from generated frames.

\noindent\textbf{Long-Horizon World Models and Memory.}
Autoregressive world models extend a video by conditioning on their own output~\cite{framepack2025,sanawm2026,wonder2026,worldtrace2026}.
Training-based approaches address long-rollout degradation through rollout-aware objectives~\cite{selfforcing2025,abotworld2026}, cycle consistency~\cite{live2026}, bidirectional autoregression~\cite{biwm2026}, or global keyframes~\cite{dcarl2026}.
\ours complements these approaches by correcting camera commands at inference time, without retraining the generator.

Spatial memories retrieve past observations by camera pose, either as stored frames or latents~\cite{lyra2_2026,worldplay2025,memorizon,reworld2026,latentspatialmemory2026} or as point caches rendered into the next view~\cite{gen3c2025,alayaworld2026,wu2025spatialmemory}. Ma et al.~\cite{closingtheloop2026} keep revisits consistent in generative rendering, where a game engine supplies exact poses and depth.
Many spatial memories associate generated frames with commanded poses~\cite{worldplay2025,lyra2_2026,memorizon,reworld2026,gen3c2025,alayaworld2026,latentspatialmemory2026,vmem2025}, potentially storing observations at incorrect locations.
Wu~\etal~\cite{wu2025spatialmemory} and WorldWarp~\cite{worldwarp} instead estimate camera poses to construct their 3D memories.
\ours uses estimated poses to correct subsequent commands towards a planned trajectory.
It applies the feedback principle of visual servoing~\cite{chaumette2006visualservo}, using a geometry foundation model~\cite{vggt2025,da3_2025,vipe2025} to estimate the camera state from generated frames.

\noindent\textbf{Evaluating Camera Control.}
Camera accuracy is measured by estimating a trajectory from the generated video~\cite{vggt2025,megasam,vipe2025} and comparing it with the commanded one, frame by frame, in translation and rotation~\cite{cameractrl2024,worldscore2025}.
Structure-from-motion and monocular estimators return poses at an arbitrary scale, so protocols remove the scale before comparing: by aligning the estimated trajectory to the commanded one~\cite{cameractrl2,worldforge2026}, by fitting a single scale factor~\cite{worldscore2025,wildworld2026,merope2026}, or by normalizing both trajectories by their extent~\cite{realcami2v2025}. Even models trained on metric or otherwise fixed-scale poses are evaluated this way~\cite{cameractrl2,realcami2v2025}.
This judges the shape of a trajectory but hides how far the camera moved. When a command has a definite size, metric or relative to the scene, the error should show it: a camera that travels three times too far has not followed its command.
ParaScale~\cite{parascale2026} exposes scale mismatch through a parallax-based metric, while GeoStream~\cite{geostream2026} tests responses to rescaled commands. We extend this examination to long autoregressive rollouts, retaining translation and rotation errors while fixing scale from the first frame rather than fitting it to the planned trajectory.
We measure the effect over long rollouts of eight released world models~\cite{lyra2_2026,sanawm2026,matrixgame35,worldwarp,dreamxworld,worldplay2025,voyager2025,vmem2025} and show how our correction improves both the camera and the generated frames.

\section{Method}
\label{sec:method}
Camera-controlled world models regress without feedback: the camera poses of each chunk are fixed before it is generated, and the model is trusted to follow them. \ours instead verifies the camera after every chunk and corrects the poses of the next one, without modifying the model.
It first measures where the camera of the last generated frame actually is (Step~1), and then re-aims the next poses (Step~2): it determines a path back to the plan and commands this motion, scaled by how far the model has moved per commanded motion so far. Both steps rely only on the generated frames and the input poses, so this procedure can be easily applied to existing world models. We formalize this loop as a single update rule.

\subsection{Problem Setup}
We start with an image $I_0$ and a \emph{plan} $\{P_j\}_{j=0}^{N}$, which contains the camera poses that the generated video should follow, one for every frame. The poses are camera-to-world transforms relative to the camera of $I_0$, written as $P_j = (R^{P}_j, \mathbf{p}_j)$ with rotation $R^{P}_j \in \mathrm{SO}(3)$ and camera position $\mathbf{p}_j \in \mathbb{R}^3$. All positions are expressed in \emph{scene units}, where one unit corresponds to the median depth of $I_0$.

The world model generates the video chunk by chunk and receives one camera pose for every frame of the upcoming chunk. We refer to these poses as \emph{commands}, $C_j = (R^{C}_j, \mathbf{c}_j)$. Once the frames
$I_0, \dots, I_t$ have been generated, the next chunk of $n$ frames therefore takes the commands $C_{t+1}, \dots, C_{t+n}$.

Existing methods set the commands for the entire video to be equal to the plan, $C_j = P_j$, and the generated frames have no influence on them. \ours instead measures the pose $M_t$ at which the last frame $I_t$ was actually generated, and replaces the planned poses with corrected commands $C^{*}_j$ (\cref{fig:pipeline}).

\paragraph{Update rule.} At each chunk boundary $t$, \ours replaces the planned poses of the next chunk by corrected commands. Two poses are available for this purpose: the measured pose $M_t$ of the latest frame, and, for each frame $t+i$ of the next chunk, a target pose $\tilde T_i$ on a path back to the plan. The camera motion required to reach $\tilde T_i$ from the measured pose is the relative transform
\begin{equation}
  \Delta_i = M_t^{-1}\,\tilde T_i .
  \label{eq:motion_req}
\end{equation}
The model is not aware of the deviation between its last command $C^{*}_t$
and the measured pose $M_t$, and it executes each new command relative to
$C^{*}_t$. We therefore apply the required motion to $C^{*}_t$ rather than
to $M_t$. In addition, since many models move further than commanded, the
motion is first reduced by the operator $\mathcal{S}_{g_t,h_t}$, whose
gains are estimated during generation. The corrected
commands are thus
\begin{equation}
  C^{*}_{t+i} = C^{*}_{t}\; \mathcal{S}_{g_t,\,h_t}(\Delta_i),
  \qquad i = 1, \dots, n,
  \label{eq:reaim}
\end{equation}
where $g_t$ denotes translation gain and $h_t$ ration gain (details in~\cref{sec:gain}). And here, the commands of the first chunk are the planned poses, $C^{*}_j = P_j$.

\subsection{Measuring the Camera Pose}
\label{sec:pose}
\label{sec:measure}

The first step is to estimate the camera pose $M_t$ in the latest frame $I_t$. The model cannot provide this pose, since its internal camera state trusts the commands. We therefore derive it from the generated frames.

At the end of every chunk, we apply a multi-view geometry model~\cite{da3_2025} to the first frame $I_0$, up to 16 evenly spaced earlier generated frames, and the latest frame $I_t$, together with the camera intrinsics. We express the predicted poses relative to the camera of $I_0$, which places them in the coordinate frame of the plan.

\noindent\textbf{Scale recovery.} The predicted poses have arbitrary scales
that are inconsistent between calls. We recover it from the first frame, for which
two depth maps are available: $d_0$, estimated once before generation and
normalized to a median of one (fixed scale), and $\tilde d_0$, the depth the geometry model assigns to the same frame but estimated with later generated images (arbitrary scale). Their ratio, taken over the pixels $p$ of the first frame,
\begin{equation}
  \sigma_t = \operatorname{median}_{p}\, \frac{d_0(p)}{\tilde d_0(p)}
  \label{eq:scale}
\end{equation}
is the conversion factor between the two units. We multiply the estimated translation of frame $I_t$ by $\sigma_t$ and keep the estimated rotation. The result is the \emph{measured pose} $M_t= (R^{M}_t, \mathbf{m}_t)$, \ie the camera pose of the latest frame in scene units.

Two choices ensure that $M_t$ reflects the generated video rather than the commands. First, the geometry model only sees images (the given first frame and the generated frames) and never sees the plan, the commands, or any other frame of the recording. Its estimate therefore reflects the camera trajectory implied by the generated frames, independently of the commanded pose. Second, the scale is determined by the first frame alone. Rescaling the measured trajectory to best fit the plan, as is common in evaluation protocols~\cite{cameractrl2024,worldscore2025}, would absorb part of the error that we seek to correct.

\noindent\textbf{Validity check.}  An incorrect estimate would directly lead to incorrect commands, so an estimate is accepted only if its geometry is reliable: enough pixels with valid depth in both maps, a ratio $d_0/\tilde d_0$ close to a single scale across the image, and valid rigid poses (thresholds: supplement). If the check fails, the rollout is stopped rather than corrected from unreliable geometry.

\begin{table*}[t]
  \centering
  \footnotesize
  \setlength{\tabcolsep}{3.6pt}\renewcommand{\arraystretch}{1.0}
  \begin{tabular}{@{}lcccccccccc@{}}
  \toprule
     & \multicolumn{2}{c}{Camera error $\downarrow$} & \multicolumn{2}{c}{vs.\ recording} & \multicolumn{6}{c}{WorldScore $\uparrow$} \\
  \cmidrule(lr){2-3}\cmidrule(lr){4-5}\cmidrule(l){6-11}
  Model & Pos. & Rot.\,($^\circ$) & LPIPS\,$\downarrow$ & DINO\,$\uparrow$ & Camera & 3D & Photo. & Style & Qual. & Overall \\
  \midrule
  \multicolumn{11}{@{}l}{\emph{DL3DV, 480 frames, $n=52$}} \\
  \addlinespace[2pt]
  Lyra-2 \cite{lyra2_2026} & 0.083 & \textbf{0.28} & 0.355 & 0.928 & 0.958 & 0.832 & 0.946 & 0.941 & 0.416 & 0.819 \\
  \oc \quad + \ours & \oc \textbf{0.017} & \oc 0.29 & \oc \textbf{0.279} & \oc \textbf{0.942} & \oc \textbf{0.963} & \oc \textbf{0.847} & \oc \textbf{0.950} & \oc 0.941 & \oc \textbf{0.419} & \oc \textbf{0.824} \\
  \lightrule
  SANA-WM \cite{sanawm2026} & 1.032 & 11.94 & 0.666 & 0.694 & 0.346 & 0.618 & 0.612 & 0.844 & 0.281 & 0.540 \\
  \oc \quad + \ours & \oc \textbf{0.056} & \oc \textbf{2.20} & \oc \textbf{0.534} & \oc \textbf{0.846} & \oc \textbf{0.772} & \oc \textbf{0.631} & \oc \textbf{0.864} & \oc \textbf{0.877} & \oc \textbf{0.340} & \oc \textbf{0.697} \\
  \lightrule
  Matrix-Game 3.5 \cite{matrixgame35} & 0.157 & 3.54 & 0.558 & 0.798 & 0.470 & \textbf{0.775} & 0.905 & 0.681 & 0.326 & 0.631 \\
  \oc \quad + \ours & \oc \textbf{0.046} & \oc \textbf{0.72} & \oc \textbf{0.469} & \oc \textbf{0.835} & \oc \textbf{0.837} & \oc 0.744 & \oc \textbf{0.908} & \oc \textbf{0.694} & \oc \textbf{0.333} & \oc \textbf{0.703} \\
  \lightrule
  WorldWarp \cite{worldwarp} & 0.263 & 11.11 & 0.503 & \textbf{0.880} & 0.256 & \textbf{0.755} & \textbf{0.952} & \textbf{0.936} & \textbf{0.358} & \textbf{0.651} \\
  \oc \quad + \ours & \oc \textbf{0.190} & \oc \textbf{9.20} & \oc \textbf{0.481} & \oc 0.874 & \oc \textbf{0.340} & \oc 0.709 & \oc 0.935 & \oc 0.914 & \oc 0.322 & \oc 0.644 \\
  \lightrule
  DreamX-World \cite{dreamxworld} & 0.229 & 9.55 & 0.619 & 0.794 & 0.103 & \textbf{0.684} & \textbf{0.927} & 0.938 & 0.296 & 0.590 \\
  \oc \quad + \ours & \oc \textbf{0.078} & \oc \textbf{2.75} & \oc \textbf{0.548} & \oc \textbf{0.820} & \oc \textbf{0.677} & \oc 0.581 & \oc 0.890 & \oc \textbf{0.945} & \oc \textbf{0.321} & \oc \textbf{0.683} \\
  \lightrule
  HY-WorldPlay \cite{worldplay2025} & 1.066 & 16.49 & 0.694 & 0.570 & 0.095 & \textbf{0.746} & 0.759 & 0.520 & 0.395 & 0.503 \\
  \oc \quad + \ours & \oc \textbf{0.060} & \oc \textbf{2.77} & \oc \textbf{0.534} & \oc \textbf{0.851} & \oc \textbf{0.731} & \oc 0.721 & \oc \textbf{0.911} & \oc \textbf{0.794} & \oc \textbf{0.446} & \oc \textbf{0.721} \\
  \midrule
  \multicolumn{11}{@{}l}{\emph{RealEstate10K, 240 frames, $n=30$}} \\
  \addlinespace[2pt]
  Voyager \cite{voyager2025} & 0.065 & 1.35 & 0.563 & \textbf{0.667} & 0.840 & \textbf{0.730} & \textbf{0.802} & \textbf{0.662} & 0.073 & 0.621 \\
  \oc \quad + \ours & \oc \textbf{0.060} & \oc \textbf{1.28} & \oc 0.563 & \oc 0.656 & \oc \textbf{0.844} & \oc 0.728 & \oc 0.796 & \oc 0.660 & \oc \textbf{0.082} & \oc \textbf{0.622} \\
  \lightrule
  VMem \cite{vmem2025} & 1.187 & 39.57 & 0.840 & 0.134 & 0.000 & 0.009 & 0.000 & 0.203 & 0.143 & 0.071 \\
  \oc \quad + \ours$^\dagger$ & \oc \textbf{0.478} & \oc \textbf{14.42} & \oc \textbf{0.696} & \oc \textbf{0.468} & \oc \textbf{0.052} & \oc \textbf{0.081} & \oc \textbf{0.051} & \oc \textbf{0.552} & \oc \textbf{0.225} & \oc \textbf{0.192} \\
  \bottomrule
  \end{tabular}
  \caption{\textbf{Camera feedback on released world models} (mean over the $n$ scenes of each dataset, no trajectory alignment). Position error in scene units (1 = typical scene depth). LPIPS, DINO: against the recorded frame at the planned pose. WorldScore: camera control after one scale fit, 3D and photometric consistency, style, quality, and their mean (Overall). Shaded: the model with our method; bold: better per model. $\dagger$: feedback through the pose memory.}
  \label{tab:main}
\end{table*}

\subsection{Steering the Path towards the Plan}
\label{sec:path}
This step determines where the camera should be during the next chunk. Since the plan continues from $P_t$, but the camera is at $M_t$, we therefore construct a \emph{target path} $\tilde T_1, \dots, \tilde T_n$ that starts at the measured pose and rejoins the plan at the end of the chunk, $\tilde T_n = P_{t+n}$.

\noindent\textbf{Target path.} The current deviation between the camera and the plan consists of the position error $\mathbf{e}_t = \mathbf{m}_t - \mathbf{p}_t$
and the rotation error $E_t = R^{M}_t (R^{P}_t)^{\top}$. The target pose $\tilde T_i = (\tilde R_i, \tilde{\mathbf{p}}_i)$ for frame $t+i$ is the planned pose, shifted by  a fraction of this deviation that decreases over the chunk:
\begin{equation}
  \tilde{\mathbf{p}}_i = \mathbf{p}_{t+i} + \Big(1 - \frac{i}{n}\Big)\mathbf{e}_t,
  \quad
  \tilde{R}_i = \operatorname{slerp}\Big(E_t, \mathbf{I};\, \frac{i}{n}\Big)\, R^{P}_{t+i}.
  \label{eq:path}
\end{equation}
The first term of each expression follows the plan, so the target path retains the planned motion within the chunk. The second term adds the current deviation and lets it fade: its weight $1 - i/n$ decreases linearly from $1 - 1/n$ at the first frame of the chunk to zero at the last frame, where the target path reaches the plan. The rotation error is reduced in the same way, by spherical interpolation between $E_t$ and the identity. Since the deviation fades over exactly one chunk, the method has no correction horizon to tune.

\noindent\textbf{Commands in the model's frame.} The target path describes where the camera should be in the scene, whereas the commands must be expressed in the terms of the model. The model associates its latest frame $I_t$ with the pose that it was commanded, $C^{*}_t$, although the camera is actually at $M_t$. We do not correct this internal state, which would require access to the internals of the model. Instead, \cref{eq:reaim} commands the required motion: the transform $\Delta_i = M_t^{-1}\tilde T_i$ leads from the measured pose to the target pose, and the same motion is applied starting from $C^{*}_t$. The commands of earlier frames, and the camera poses that the model stores for them in its memory remain unchanged, and the new commands continue the previous ones without a discontinuity. In the first chunk, the commands equal the plan, since $M_0 = C^{*}_0 = P_0$. We call \cref{eq:path,eq:reaim} \emph{re-aiming}.

\subsection{Motion Gain Compensation}
\label{sec:gain}

So far we assume that the model executes each motion at its nominal magnitude. In practice, many models move considerably farther; in open-loop generation, some travel several times the length of the plan. For such models, each correction is executed too strongly and overshoots the plan, the next correction can overshoot in the opposite direction, and the camera oscillates around the plan. We address this via \textit{motion gain compensation}: we divide each correction by the \emph{motion gain} $g$ of the model, \ie the ratio between the executed and the commanded motion. Since $g$ is not known in advance and differs between models, we estimate it during generation.

For each generated chunk $k$, let $\ell_k$ be the commanded camera displacement and $a_k$ the measured displacement along the commanded direction. We estimate the translation gain as
\begin{equation}
  g_t = \max\Big(1,\; \frac{\sum_k a_k}{\sum_k \ell_k + \epsilon}\Big),
  \label{eq:gain}
\end{equation}
where $\ell_k = \lVert \mathbf{d}^{C}_k \rVert$,
$a_k = \langle \mathbf{d}^{M}_k, \mathbf{d}^{C}_k \rangle / (\ell_k + \epsilon)$, $\epsilon = 10^{-8}$, with $\mathbf{d}^{C}_k$ and $\mathbf{d}^{M}_k$ the commanded and measured displacements over chunk $k$, both expressed in the camera frame at the start of the chunk. 
The rotation gain $h_t$ is obtained in the same way from the commanded and measured rotations. Both gains start at one and keep their previous value while $\sum_k a_k$ is not positive. The operator $\mathcal{S}_{g_t,h_t}$ in \cref{eq:reaim} then divides the translation of the required motion $\Delta_i$ by $g_t$ and its rotation angle by $h_t$, while keeping the rotation axis.

Three choices in \cref{eq:gain} make the estimate reliable.  First, since the measured poses are noisy, counting the full distance travelled would treat every sideways jitter as additional motion. Along the commanded direction, such jitter cancels out over time, while sideways drift is still corrected by the target path. Second, we accumulate the motion since the start of the video, which stabilizes the estimate as the video progresses. Third, the gain is rectified, i.e. bounded below by one, so a model that moves less than commanded is left unchanged. Without this bound, a gain below one would enlarge the commands.

\makeatletter
\@ifundefined{textcolor}{%
  \providecommand{\good}[1]{#1}\providecommand{\bad}[1]{#1}}{%
  \providecommand{\good}[1]{\textcolor[HTML]{1F7A45}{#1}}\providecommand{\bad}[1]{\textcolor[HTML]{C0392B}{#1}}}
\@ifundefined{cellcolor}{%
  \providecommand{\oc}{}}{%
  \definecolor{oursrow}{HTML}{E3EEFC}\providecommand{\oc}{\cellcolor{\oursrow}}}
\makeatother

\begin{figure}[t]
  \centering
  \includegraphics[width=\linewidth]{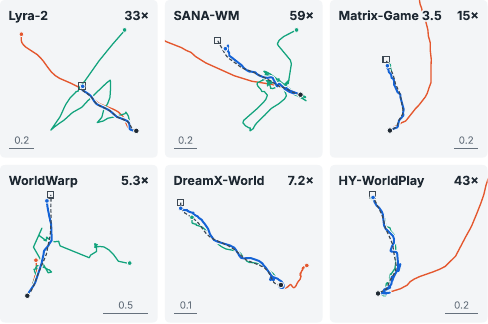}
  \caption{\textbf{One scene per model, seen from above.} The plan (dashed) runs from the black dot to the open square. Orange: world model; green: without gain compensation; blue: \ours. Corner: error reduction in this scene; bar: scene units. Re-aiming alone weaves around the plan on Lyra-2, SANA-WM and WorldWarp; with the gain compensation the camera stays close.}
  \label{fig:rgc}
\end{figure}

\section{Experiments}
\label{sec:experiments}

\subsection{Experimental Setup}
\label{sec:exp_setup}
\paragraph{Models and data.}
We evaluate eight camera-controlled world models across two datasets, using their released weights and inference settings.
On 52 scenes from the DL3DV evaluation set~\cite{dl3dv}, we test Lyra~2~\cite{lyra2_2026}, SANA-WM~\cite{sanawm2026}, Matrix-Game~3.5~\cite{matrixgame35}, WorldWarp~\cite{worldwarp}, DreamX-World~\cite{dreamxworld}, and HY-WorldPlay~\cite{worldplay2025}.
Each rollout starts from the first recorded image and follows a 480-frame trajectory estimated from the recording by ViPE~\cite{vipe2025}.
Each model receives trajectories in its native scale convention; WorldPlay's key inputs are derived from the commanded poses using its own conversion rule.
On RealEstate10K~\cite{zhou2018stereo}, we evaluate Voyager~\cite{voyager2025} and VMem~\cite{vmem2025} on the 30 long clips with 240-frame rollouts.

\paragraph{Metrics.}
\ours estimates camera poses using DA3~\cite{da3_2025}, while evaluation uses ViPE~\cite{vipe2025} on the completed video, thereby separating our feedback from the evaluation target.
We express the estimated trajectory in the plan's coordinate system using the first frame's pose and depth scale (Eq.~\eqref{eq:scale}), without fitting it to the planned trajectory.
We employ \emph{position error} to measure the distance between estimated and planned camera positions in scene units and \emph{rotation error} to measure their angular difference.
Both are averaged over all frames.
LPIPS~\cite{lpips} and DINO similarity~\cite{dinov2} measure agreement with recorded reference frames at the planned poses, reflecting both viewpoint and appearance differences.
WorldScore~\cite{worldscore2025} additionally assesses camera control, consistency, and visual quality without reference recordings.

\begin{figure*}[t]
  \centering
  \includegraphics[width=\linewidth]{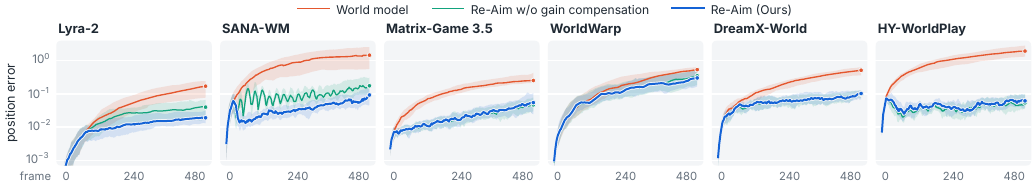}
  \caption{\textbf{Feedback keeps the error low.} Position error at every frame, on a log scale. Line: median over the scenes; band: the middle half of the scenes. With feedback the error stays lower and grows more slowly.}
  \label{fig:time}
\end{figure*}

\paragraph{Baselines and ablations.}
Table~\ref{tab:main} reports the baseline \emph{world model} together with our proposed adapter method.
The standard variants differ only in camera inputs; VMem additionally requires updating its pose memory ($\dagger$ in Table~\ref{tab:main}).
On DL3DV, we report all 312 model-scene pairs.
An ablation with $g_t=h_t=1$ isolates gain compensation (Figs.~\ref{fig:rgc}-\ref{fig:time}, Table~\ref{tab:paired}).
We also compare against fixed-gain calibration estimated from a rollout prefix or a complete baseline run (Table~\ref{tab:calib}).

\begin{table}[t]
    \centering
  \footnotesize
  \setlength{\tabcolsep}{3.1pt}\renewcommand{\arraystretch}{0.84}
  \begin{tabular}{@{}lcccc@{}}
  \toprule
   & & \multicolumn{2}{c}{Calibration} & \\
  \cmidrule(lr){3-4}
  Model & World model & Prefix & Full run & \ours \\
  \midrule
  SANA-WM \cite{sanawm2026} & 0.793\,/\,0.673 & 0.209\,/\,0.650 & 0.122\,/\,0.595 & \textbf{0.040\,/\,0.530} \\
  HY-WorldPlay \cite{worldplay2025} & 1.129\,/\,0.703 & 0.553\,/\,0.700 & 0.783\,/\,0.693 & \textbf{0.052\,/\,0.558} \\
  Lyra-2 \cite{lyra2_2026} & 0.063\,/\,0.378 & 0.031\,/\,0.322 & 0.017\,/\,0.301 & \textbf{0.009\,/\,0.251} \\
  \bottomrule
  \end{tabular}
  \caption{\textbf{Calibration against feedback}. Position error\,/\,LPIPS, medians of 20 scenes per model.}
  \label{tab:calib}
  \vspace{6pt}
  \centering
  \footnotesize
  \setlength{\tabcolsep}{6pt}\renewcommand{\arraystretch}{0.84}
  \begin{tabular}{@{}lrrrr@{}}
  \toprule
   & Win rate & \multicolumn{3}{c}{Scenes} \\
  \cmidrule(l){3-5}
  Model & (\%) & better & same & worse \\
  \midrule
  Matrix-Game 3.5 \cite{matrixgame35} & 31.6 & 6 & 33 & 13 \\
  HY-WorldPlay \cite{worldplay2025} & 32.1 & 9 & 24 & 19 \\
  DreamX-World \cite{dreamxworld} & 50.0 & 11 & 30 & 11 \\
  Voyager \cite{voyager2025} & 64.7 & 11 & 13 & 6 \\
  WorldWarp \cite{worldwarp} & 69.2 & 9 & 39 & 4 \\
  \oc Lyra-2 \cite{lyra2_2026} & \oc 83.9 & \oc 26 & \oc 21 & \oc 5 \\
  \oc SANA-WM \cite{sanawm2026} & \oc \textbf{93.6} & \oc \textbf{44} & \oc 5 & \oc 3 \\
  \midrule
  \textbf{Overall} & \textbf{65.5} & \textbf{116} & \textbf{165} & \textbf{61} \\
  \bottomrule
  \end{tabular}
  \caption{\textbf{\emph{Re-Aim} with and without motion gain.} We show \ours with and without motion gain compensation. Better/worse indicate position-error changes exceeding $1.2\times$; remaining scenes are unchanged. Win rate is better/(better+worse), excluding unchanged scenes. Overall pools counts across models. Shaded: the two models that overshoot.}
  \label{tab:paired}
\end{table}

\subsection{Camera Drift in World Models}
We first examine how closely the world models follow their plan without feedback. Across the six base models on DL3DV, deviation of generated camera paths ranges from $0.46$ to $4.0$ times the planned length. The error goes both ways: SANA-WM and HY-WorldPlay travel $4.0$ and $3.5$ times the planned length, while WorldWarp covers less than half of it. Path length alone does not capture the drift either: DreamX-World travels $0.97$ times the planned length, yet its mean position error is $0.229$ and its rotation error is $9.6^\circ$. The orange curves in \cref{fig:time} show that the
error is not a constant offset but accumulates over the entire rollout on all six models.
These results reveal substantial differences between requested and realized camera motion.
However, trajectory alignment conceals much of this discrepancy.
Fitting a scale or aligning the estimated trajectory to the plan reduces the reported position error by $75\%$ on WorldWarp and by up to $95\%$ on SANA-WM and HY-WorldPlay (supplement). The models that drift most are thus also those whose drift is concealed most. The drift also affects what the frames show: within each DL3DV model, rollouts with a larger position error have a larger LPIPS distance to the recording (Spearman $\rho = 0.53$--$0.82$, computed over the rollouts with and without \ours).
We therefore evaluate at a fixed scale and without subsequent trajectory fitting.

\subsection{Camera Control across Frozen Models}
\label{sec:q_reaim}
\Cref{tab:main} compares each world model with and without \ours. We can summarize four observations. 

\paragraph{Trajectory accuracy.}
\ours reduces mean position error across all eight evaluated models without fine-tuning or retraining (Table~\ref{tab:main}).
On DL3DV, the reduction reaches approximately $18\times$ on SANA-WM and HY-WorldPlay, $5\times$ on Lyra-2, and $3\times$ on Matrix-Game~3.5 and DreamX-World. \ours lowers the mean position error on all six DL3DV models and in 298 of the 312 model-scene pairs. The mean rotation error falls on five of the six: from $11.94^\circ$ to $2.20^\circ$ on SANA-WM, from $3.54^\circ$ to $0.72^\circ$ on Matrix-Game~3.5 and from $16.49^\circ$ to $2.77^\circ$ on HY-WorldPlay; on Lyra-2 it was already below $0.3^\circ$. The corrected cameras also travel closer to the planned distance: the path of SANA-WM shrinks from $4.0$ to $1.5$ times the planned length, and that of HY-WorldPlay from $3.5$ to $1.8$ (supplement).
Over the rollout, position errors remain substantially lower and grow more slowly than without feedback (Fig.~\ref{fig:time}).

\paragraph{Qualitative results.} Fig.~\ref{fig:hero} shows one scene per model. Without feedback, the frames remain plausible but show another place: HY-WorldPlay drifts over a lotus pond while the plan climbs a stone staircase, and SANA-WM leaves the playground it started at. A viewer who sees only the generated video cannot notice this drift, because each frame looks plausible on its own. It becomes visible only when the video is compared with the planned path or with the recorded view. With \ours, the same rollouts stay on the staircase and at the playground, and their last frames match the recorded views. Seen from above (Fig.~\ref{fig:rgc}), the corrected paths follow the plan to its end.

\paragraph{Reference-view agreement and consistency.}
Improved camera tracking also brings generated frames closer to the recorded views: LPIPS improves in 298 of 312 DL3DV model-scene pairs, consistent with the qualitative comparisons (Fig.~\ref{fig:hero}). On HY-WorldPlay, DINO similarity rises from $0.57$ to $0.85$ and LPIPS falls from $0.69$ to $0.53$.
WorldScore's camera-control score increases on all eight models, and its overall score improves on five of the six DL3DV models (Table~\ref{tab:main}).
Visual-quality gains are strongest on SANA-WM and HY-WorldPlay, which exhibit initial drift in the original model.
Better tracking can cost 3D consistency: WorldScore's 3D-consistency score (3D column in Table~\ref{tab:main}) decreases on four of the six DL3DV models, by at most $0.05$ on three and by $0.10$ on DreamX-World.
On three of these four models, the corrected camera travels farther than before.

\paragraph{Transfer and applicability.}
On RealEstate10K, Voyager already tracks the planned trajectory closely; \ours further reduces its position error from $0.065$ to $0.060$.
VMem~\cite{vmem2025} requires an additional adaptation: its per-call translation normalization prevents commands from retaining a fixed motion scale.
We therefore update its pose memory with estimated poses and directly supply the target path, $C^*_{t+i}=\tilde T_i$.
This variant reduces position error by $2.5\times$ and rotation error by $2.7\times$, although residual drift remains (Table~\ref{tab:main}).
Together, these results demonstrate transfer across frozen models while distinguishing command-only feedback from VMem's memory-update variant.

\subsection{Ablations and Analysis}
\label{sec:q_rgc}

\paragraph{Fixed calibration versus feedback.}
We compare online feedback against fixed-gain calibration on 20 scenes each of three models (Table~\ref{tab:calib}).
\emph{Prefix calibration} estimates the gain from the start of the rollout; \emph{full-run calibration} estimates it retrospectively from a complete baseline rollout.
Both then generate new rollouts using a fixed correction.
\ours achieves lower position error than either baseline on every tested SANA-WM and HY-WorldPlay scene.
On Lyra-2, full-run calibration comes closest, but retains approximately twice \ours's median error.
On SANA-WM, prefix calibration and \ours produce similar path lengths ($1.52$ and $1.54$ times the plan), yet calibration retains approximately five times the median position error.
Matching motion magnitude alone is therefore insufficient for accurate trajectory tracking.

\paragraph{Effect of gain compensation.}
We isolate motion gain compensation by ablating it from the full \ours.
Excessive motion response can cause successive corrections to overshoot.
On SANA-WM, feedback without gain compensation reduces position error but increases path length from $4.0$ to $5.6$ times the plan as corrections overshoot (Fig.~\ref{fig:rgc}).
Enabling gain compensation improves $93.6\%$ of meaningfully changed scenes on SANA-WM and $83.9\%$ on Lyra-2, with a pooled win rate of $65.5\%$ across seven models; changes are defined by a $1.2\times$ error threshold (Table~\ref{tab:paired}).
It substantially benefits overshooting models while retaining the main feedback gains elsewhere, where mean error changes by $-6$ to $+30\%$ and unnecessary damping can occur.
Rectification prevents excessive input amplification when estimated gains approach zero (see supplementary).

\begin{table}[t]
  \centering\footnotesize\setlength{\tabcolsep}{10pt}\renewcommand{\arraystretch}{1.0}
  \begin{tabular}{@{}lrccr@{}}
  \toprule
   & & \multicolumn{3}{c}{All scenes} \\
  \cmidrule(lr){3-5}
  Model & Steps & without & with & extra \% \\
  \midrule
  Lyra-2 \cite{lyra2_2026} & 5 & 15.1 & 15.2 & $+0.3$ \\
  SANA-WM \cite{sanawm2026} & 19 & 14.6 & 15.9 & $+9.3$ \\
  Matrix-Game 3.5 \cite{matrixgame35} & 41 & 14.5 & 15.9 & $+10.0$ \\
  WorldWarp \cite{worldwarp} & 5 & 17.8 & 17.9 & $+0.9$ \\
  DreamX-World \cite{dreamxworld} & 40 & 25.6 & 28.0 & $+9.2$ \\
  HY-WorldPlay \cite{worldplay2025} & 30 & 10.0 & 14.4 & $+43.3$ \\
  Voyager \cite{voyager2025} & 5 & 65.2 & 65.5 & $+0.4$ \\
  VMem$^\dagger$ \cite{vmem2025} & 59 & 55.7 & 63.3 & $+13.6$ \\
  \bottomrule
  \end{tabular}
  \caption{\textbf{Cost of \ours}: minutes per video without and with it (steps: camera measurements). All scenes: medians, extra per scene. $\dagger$: every four-frame call is measured.}
  \label{tab:cost}
\end{table}

\subsection{Efficiency and Limitations}

\paragraph{Computational cost.}
\label{sec:cost}
\ours adds one camera-pose estimate per feedback step, taking $1.4$--$3.5$~sec.
Runtime overhead is below $1\%$ for five feedback steps and approximately $10\%$ for $20$--$40$ steps (Table~\ref{tab:cost}).
Single-scene checks on dedicated GPUs show less than $15\%$ overhead for each tested model.
Peak GPU memory increases by at most $2.5$\,GiB.

\noindent\textbf{Implementation.} Re-Aim runs once per generated chunk, which gives $5$ to $59$ feedback steps per rollout depending on the model (Table~\ref{tab:cost}). DA3 receives at most $16$ generated frames per step, together with the known intrinsics. No parameter is tuned per model or per scene.

\paragraph{Limitations and future work.}
\label{sec:limits}
Feedback improves control within the generator's motion capacity.
For WorldWarp, it increases path coverage from under half to approximately $70\%$ of the planned length, but limiting the feedback on the motion response constrains the error reduction to $1.4\times$.
More accurate tracking also lowers 3D consistency on four of the six DL3DV models. Our evaluation covers static scenes with one seed per scene, leaving dynamic environments and sensitivity to generation randomness for future study.

\section{Conclusion}
\label{sec:conclusion}

We showed that released video world models exhibit camera drift that standard trajectory alignment can conceal.
\emph{Re-Aim} closes the loop by estimating generated camera poses and adapting subsequent camera inputs to follow the planned trajectory.
Across all eight evaluated models, it reduces position error, with independent pose evaluation and recorded reference views supporting improved camera faithfulness.
These gains require no fine-tuning or retraining: the generators remain frozen.
Our results establish camera feedback as a transferable mechanism for unlocking more accurate control from existing video world models.
By grounding generation in observed camera motion, Re-Aim paves the way towards world models that unite compelling imagery with precise, controllable exploration.

\section*{LLM Usage Statement}
We used the LLM-based assistants, Claude (Anthropic) and Codex (OpenAI). They helped write and debug the research code, model wrappers and evaluation scripts and run experiments. They were also used for paper drafting and text editing. Finally, they helped screen and identify related works. We reviewed all code and paper content and take full responsibility for the paper.

{\small\raggedbottom
\bibliographystyle{ieeenat_fullname}
\bibliography{main}
\clearpage}

\clearpage
\setcounter{page}{1}
\renewcommand{\thepage}{S\arabic{page}}
\maketitlesupplementary

\makeatletter
\@ifundefined{textcolor}{%
  \providecommand{\good}[1]{#1}\providecommand{\bad}[1]{#1}}{%
  \providecommand{\good}[1]{\textcolor[HTML]{1F7A45}{#1}}\providecommand{\bad}[1]{\textcolor[HTML]{C0392B}{#1}}}
\@ifundefined{cellcolor}{%
  \providecommand{\oc}{}}{%
  \definecolor{oursrow}{HTML}{E3EEFC}\providecommand{\oc}{\cellcolor{oursrow}}}
\providecommand{\ie}{i.e.}\providecommand{\eg}{e.g.}\providecommand{\vs}{vs.}
\makeatother
\renewcommand{\thesection}{\Alph{section}}
\renewcommand{\theHsection}{supp.\arabic{section}}
\renewcommand{\thefigure}{S\arabic{figure}}
\renewcommand{\thetable}{S\arabic{table}}
\renewcommand{\theequation}{S\arabic{equation}}
\setcounter{section}{0}\setcounter{figure}{0}\setcounter{table}{0}\setcounter{equation}{0}

This supplement defines the terms and scope of Re-Aim (Sec.~\ref{sec:supp_terms}), details the method (Secs.~\ref{sec:supp_notation}--\ref{sec:supp_model}), the models and the evaluation (Secs.~\ref{sec:supp_units}--\ref{sec:supp_align}), and reports further ablations, results, failure cases, and qualitative examples (Secs.~\ref{sec:supp_ablation}--\ref{sec:supp_qual}).

\section{Terms and Scope}
\label{sec:supp_terms}

Table~\ref{tab:terms} defines the terms used in the paper; the symbols of the method are listed in Table~\ref{tab:notation}.

\begin{table*}[!tp]
  \centering\small
  \setlength{\tabcolsep}{6pt}
  \begin{tabular}{@{}p{0.2\linewidth}p{0.76\linewidth}@{}}
    \toprule
    Term & Meaning in this paper \\
    \midrule
    World model & A video generator that synthesizes, chunk by chunk, the video recorded by a camera moving along a given path, starting from an initial image. We adopt the term used by the evaluated models; it does not refer to world models for planning or reinforcement learning. \\
    Camera-controlled & The viewpoint is an explicit input, given as one camera pose per frame or as actions derived from these poses. \\
    Chunk, chunk boundary & The frames generated in one call of the model (4 to 80 frames in our experiments); the last frame generated so far, at which Re-Aim measures the camera and corrects the commands of the next chunk. \\
    Rollout & One complete generated video: 480 frames on DL3DV and 240 frames on RealEstate10K (160 frames in the VMem pilot). \\
    Without feedback & All commands are fixed before generation and equal the plan, as in the released models (open-loop generation). \\
    Camera feedback & The commands of the next chunk depend on the camera observed in the frames generated so far. \\
    Drift & The deviation of the measured camera from the plan. \\
    Re-aiming & Computing the commands that move the camera along the target path back to the plan (Eqs.~(2) and~(4) of the paper). \\
    Motion gain & The ratio between the executed and the commanded motion; a gain of one means that the model moves as commanded. \\
    Gain compensation & Dividing the commanded motion by the estimated translation and rotation gains $g_t$ and $h_t$, which are bounded below by one (Sec.~3.4 of the paper). \\
    Scene unit & The median depth of the first frame $I_0$. All positions and position errors are expressed in this unit. \\
    \bottomrule
  \end{tabular}
  \caption{\textbf{Terminology.} Terms used in the paper and in this supplement.}
  \label{tab:terms}
\end{table*}

\paragraph{Applicable models.} Re-Aim assumes that the generator (i) generates the video in chunks, each conditioned on the previously generated frames; (ii) accepts camera poses at inference time, which can be set right before each chunk; and (iii) interprets each new pose relative to the poses it received before (Sec.~\ref{sec:supp_notes}). It requires no access to weights, latents, or attention maps. VMem, which stores the commanded poses in an explicit memory, is handled by the memory-update variant of Sec.~4.3 of the paper. All rollouts start from a recorded image so that the generated frames can be compared with the real camera; Re-Aim itself needs only the first image and its estimated depth.

\paragraph{Chunk length.} We keep the generation schedule of each released model and apply one correction at every chunk boundary, so the number of feedback steps is set by the model (Table~\ref{tab:chunks}). The target path of Eq.~(4) of the paper is defined for any chunk length. Re-Aim lowers the error with few and with many feedback steps, \eg, by $4.9\times$ on Lyra-2 with five corrections per video and by $3.4\times$ on Matrix-Game~3.5 with $41$.

\begin{table}[!tbp]
  \centering\small
  \setlength{\tabcolsep}{5pt}
  \begin{tabular}{@{}lccc@{}}
    \toprule
     & Nominal frames & Feedback & Position error \\
    Model & per chunk & steps & reduction \\
    \midrule
    Lyra-2 & 80 & 5 & $4.9\times$ \\
    SANA-WM & 24 & 19 & $18\times$ \\
    Matrix-Game 3.5 & 12 & 41 & $3.4\times$ \\
    WorldWarp & 80 & 5 & $1.4\times$ \\
    DreamX-World & 12 & 40 & $2.9\times$ \\
    HY-WorldPlay & 16 & 30 & $18\times$ \\
    Voyager & 40 & 5 & $1.1\times$ \\
    VMem$^\dagger$ & 4 & 59 & $2.5\times$ \\
    \bottomrule
  \end{tabular}
  \caption{\textbf{Chunk length and number of feedback steps.} \emph{Feedback steps}: corrections per video, one at each of the $K-1$ internal boundaries of $K$ calls (\eg, Lyra-2: $480/80=6$ calls, 5 steps; as in Table~4 of the paper). Calls may differ in length or overlap, so this number is not always the video length divided by the nominal chunk length. \emph{Position error reduction}: mean position error of the world model divided by that of Re-Aim (Table~1 of the paper); above $1\times$, Re-Aim lowers the error. $\dagger$: memory-update variant.}
  \label{tab:chunks}
\end{table}

\section{Notation and Algorithm}
\label{sec:supp_notation}

Table~\ref{tab:notation} lists the symbols of the method section, and Algorithm~\ref{alg:loop} summarizes one step of Re-Aim as used for seven of the eight models; for VMem, the command update is replaced by the memory-update variant (Sec.~\ref{sec:supp_full}).

\begin{table}[!tbp]
  \centering\small
  \setlength{\tabcolsep}{4pt}
  \begin{tabular}{@{}lp{0.64\linewidth}@{}}
    \toprule
    Symbol & Meaning \\
    \midrule
    \multicolumn{2}{@{}l}{\emph{Indices}} \\
    $j=0,\dots,N$ & frame; frame $0$ is the given image \\
    $t$ & chunk boundary: last frame generated so far \\
    $n$ & number of frames in the next chunk \\
    $i=1,\dots,n$ & frame within the next chunk \\
    $k$ & chunk \\
    \midrule
    \multicolumn{2}{@{}l}{\emph{Poses} (camera-to-world, relative to the camera of $I_0$)} \\
    $P_j=(R^P_j,\mathbf p_j)$ & plan: where the camera should be \\
    $C_j=(R^C_j,\mathbf c_j)$ & command: the pose passed to the model; without feedback, $C_j=P_j$ \\
    $C^*_j$ & corrected command of Re-Aim; $C^*_0=P_0$ \\
    $M_t=(R^M_t,\mathbf m_t)$ & measured pose: where the camera is \\
    $\tilde T_i=(\tilde R_i,\tilde{\mathbf p}_i)$ & target pose of frame $t+i$ on the path from $M_t$ back to the plan \\
    $\Delta_i=M_t^{-1}\tilde T_i$ & motion required to reach $\tilde T_i$ \\
    \midrule
    \multicolumn{2}{@{}l}{\emph{Measuring the camera and steering the path}} \\
    $I_j$ & frame $j$ of the video \\
    $d_0$ & depth of $I_0$, estimated once before generation (fixed scale) \\
    $\tilde d_0$ & depth of $I_0$ assigned by the geometry model at boundary $t$ (arbitrary scale) \\
    $\sigma_t$ & conversion factor from the geometry model's scale to scene units \\
    $\mathbf e_t=\mathbf m_t-\mathbf p_t$ & position error at frame $t$ \\
    $E_t=R^M_t(R^P_t)^{\!\top}$ & rotation error at frame $t$ \\
    \midrule
    \multicolumn{2}{@{}l}{\emph{Motion gain compensation}} \\
    $\mathbf d^C_k$, $\mathbf d^M_k$ & commanded and measured displacement over chunk $k$ \\
    $\ell_k$, $a_k$ & length of $\mathbf d^C_k$; component of $\mathbf d^M_k$ along it \\
    $\epsilon=10^{-8}$ & constant that prevents a division by zero \\
    $g_t$, $h_t$ & translation and rotation gain, bounded below by one \\
    $S_{g,h}$ & divides the translation of a motion by $g$ and its rotation angle by $h$ \\
    \bottomrule
  \end{tabular}
  \caption{\textbf{Notation.} Symbols of the method section, grouped by the step in which they appear. All positions and distances are expressed in scene units, where one unit corresponds to the median depth of $I_0$.}
  \label{tab:notation}
\end{table}

\begin{algorithm}[!tbp]
\caption{Re-Aim (command feedback), one step at chunk boundary $t$}
\label{alg:loop}
\begin{algorithmic}[1]
\Require plan $P$; generated frames $I_{0:t}$; last command $C^*_t$; accumulated gain sums
\Statex \textbf{Initialization:} $C^*_0=P_0$, $g=h=1$; the first chunk is generated with the plan
\State estimate $M_t$ from the generated frames \Comment{Step 1, Eq.~(3)}
\State \textbf{if} the validity check fails (Sec.~\ref{sec:supp_notes}) \textbf{then} stop the rollout
\State add chunk $k$ to the gain sums; update $g_t$, $h_t$ \Comment{Eq.~(5), Eq.~\eqref{eq:supp_gain}}
\For{$i=1,\dots,n$}
  \State $\tilde T_i \gets$ target pose on the path from $M_t$ back to the plan \Comment{Step 2, Eq.~(4)}
  \State $\Delta_i \gets M_t^{-1}\tilde T_i$ \Comment{Eq.~(1)}
  \State $C^*_{t+i} \gets C^*_t\,S_{g_t,h_t}(\Delta_i)$ \Comment{Eq.~(2)}
\EndFor
\State generate frames $t{+}1,\dots,t{+}n$ with commands $C^*_{t+1:t+n}$; $t\gets t+n$
\Statex Repeat until all $N$ frames are generated.
\end{algorithmic}
\end{algorithm}

\section{Further Details of the Method}
\label{sec:supp_notes}

\paragraph{Commands in the model's frame.} Eq.~(2) of the paper applies the required motion $\Delta_i=M_t^{-1}\tilde T_i$ to the last command $C^*_t$, so that, with unit gains, $(C^*_t)^{-1}C^*_{t+i} = M_t^{-1}\tilde T_i$. This is exact for a generator that executes each new command relative to its last command (Sec.~3.3 of the paper), and the consistent improvements on the six DL3DV models and on Voyager show that this holds sufficiently well in practice. Re-Aim thereby keeps new commands consistent with the model's own record of the camera without accessing it. VMem uses the stored poses to build and query its memory, so we additionally replace them by the measured ones (Sec.~\ref{sec:supp_full}).

\paragraph{The operator $S_{g,h}$.} For $\Delta_i=(R^\Delta_i,\boldsymbol\delta_i)$, $S_{g,h}(\Delta_i)=\bigl(\exp(\tfrac1h\log R^\Delta_i),\ \tfrac1g\,\boldsymbol\delta_i\bigr)$: it divides the translation by $g$ and the rotation angle by $h$ and keeps the rotation axis. The commanded positions of the next chunk thus follow a copy of the target path anchored at $C^*_t$ and shrunk towards it, and likewise for the orientations. For $g=h=1$, $S$ is the identity (Re-Aim without gain compensation).

\paragraph{Pose estimator and validity check.} Re-Aim measures the camera with DA3~\cite{da3_2025} (\texttt{DA3NESTED-GIANT-LARGE-1.1}), which receives the selected frames and the intrinsics but neither the plan nor the commands; the evaluation uses a different estimator, ViPE (Sec.~\ref{sec:supp_protocol}). An estimate is accepted only if (i) at least 256 pixels and at least $20\%$ of the first frame have valid depth in both depth maps, (ii) the ratio $d_0/\tilde d_0$ is close to a single scale, \ie, its 90th over its 10th percentile is at most 4, and (iii) every pose is a valid rigid transformation with finite entries. Otherwise, the rollout of that scene is stopped, and no command is computed from the rejected estimate.

\paragraph{Gain estimation.} For the rotation gain $h_t$, $\mathbf d^C_k$ and $\mathbf d^M_k$ in Eq.~(5) of the paper are the axis--angle vectors of the commanded and measured relative rotations over chunk $k$, in the camera frame at the start of the chunk. The commanded motion is that of the commands actually sent, so the estimate remains valid while gain compensation is active. A chunk without commanded motion contributes nothing ($\ell_k=a_k=0$), and a contribution that is not finite is discarded before it enters the sums. With $A_t=\sum_k a_k$ and $L_t=\sum_k \ell_k$ up to boundary $t$, the complete update reads
\begin{equation}
  g_t=\begin{cases}\max\!\bigl(1,\,A_t/(L_t+\epsilon)\bigr) & \text{if } A_t>0,\\ g_{t'} & \text{otherwise},\end{cases}
  \label{eq:supp_gain}
\end{equation}
where $t'$ is the previous boundary and the initial gain is one; $h_t$ is updated analogously. Beyond the rectification and these numerical conditions, the estimator has no threshold, window, or clipping parameter, and it is the same for all models and scenes.

\section{Relation to Visual Servoing}
\label{sec:supp_servo}

Like position-based visual servoing~\cite{chaumette2006visualservo}, Re-Aim estimates the camera pose from the images, computes its error with respect to the goal, and commands a motion that reduces it, taking into account that corrections overshoot if the system moves farther than assumed. It differs in four respects: the controlled system is a generative model whose camera exists only in the generated frames; its response is unknown and varies across models and scenes, so Re-Aim estimates it during the rollout instead of calibrating it; the loop acts only once per chunk, after 4 to 80 frames; and the goal is a path rather than a fixed pose.

\section{A Scalar Model of Camera Feedback}
\label{sec:supp_model}

A scalar model, which serves as an illustration only, shows why the motion gain matters and why the gain estimate is bounded below by one. Suppose the generator moves $\gamma$ times as far as commanded, and let $\mathbf e_k$ be the position error after chunk $k$ and $\mathbf u_k$ the planned motion of the next chunk. Without feedback, $\mathbf e_{k+1} = \mathbf e_k + (\gamma-1)\,\mathbf u_k$, so the error accumulates. With Re-Aim, the command is the remaining motion $\mathbf u_k-\mathbf e_k$ divided by the gain $g$ in use, which yields
\begin{equation}
  \mathbf e_{k+1} = \Bigl(1-\frac{\gamma}{g}\Bigr)\bigl(\mathbf e_k-\mathbf u_k\bigr) .
  \label{eq:supp_closed}
\end{equation}
The error is damped rather than accumulated if $g>\gamma/2$. For $g=1$ and $\gamma>1$, each correction overshoots, and for $\gamma\ge2$ the oscillation no longer decays. For a constant $\mathbf u$ and a stable loop, the error converges to $(1-g/\gamma)\,\mathbf u$, which vanishes for $g=\gamma$. Overestimating the gain thus preserves stability but introduces a tracking lag, whereas underestimating it below $\gamma/2$ causes oscillation or divergence. This asymmetry motivates bounding the estimate below by one, so that gain compensation never enlarges the commands; the bound is a conservative design choice rather than a guarantee of stability. The model assumes a constant response and no measurement noise, whereas Re-Aim estimates the gain online from noisy measurements (Sec.~\ref{sec:supp_ablation}).

\section{Models and Scale Conventions}
\label{sec:supp_units}

All models are run with their released weights and the generation settings recommended by their authors; the runs of a scene with and without Re-Aim use identical settings, initial frame, and seed. Re-Aim uses the same controller settings for all models and scenes. Model-specific adaptations concern only the camera-input conventions of each model, the memory-update variant of VMem, and the inference compatibility changes of Sec.~\ref{sec:supp_full}. Each model receives the plan in its native scale convention (Sec.~4.1 of the paper): for models that expect metric translations, the plan, given in scene units, is multiplied by an estimate $m$ of the meters per scene unit, obtained from a single-image metric depth estimate of the first frame (median $4.0$\,m over the 52 scenes; $3.1$ to $7.2$\,m for 80\% of them). HY-WorldPlay additionally takes a discrete key input with each pose; our adapter derives it from consecutive commanded poses with the rule of the model's inference code, so re-aimed commands always come with matching keys.

\paragraph{Motion gain versus unit conversion.} A wrong unit conversion would make a model move too far or too little by a fixed factor, but this does not explain the measured drift. First, a fixed correction factor, even one fitted to the finished video, remains far less accurate than Re-Aim (Table~2 of the paper). Second, SANA-WM and Matrix-Game~3.5 receive the plan through the same conversion, yet without feedback the former travels $4.0$ times the planned length and the latter $1.1$ times (Table~\ref{tab:main_full}). Gain compensation corrects a persistent excessive response whether it arises from the generator or from the conversion, and for models that move less than commanded, the rectifier prevents amplification while re-aiming still corrects the accumulated error.

\section{Evaluation Protocol}
\label{sec:supp_protocol}

Camera control is typically evaluated by estimating the trajectory of the generated video with a structure-from-motion or SLAM system and comparing it with the plan after fitting a scale or a similarity transform (\eg, WorldScore~\cite{worldscore2025}). We use the same type of estimator, ViPE~\cite{vipe2025}, but fit nothing to the plan.

\paragraph{Coordinate frame and scale.} ViPE returns camera poses and a depth map of the first frame in a common, arbitrary scale. We express all poses relative to the first one and multiply their translations by $\sigma=\operatorname{median}_p d_0(p)/\tilde d_0(p)$, analogously to Eq.~(3) of the paper, where $\tilde d_0$ is ViPE's depth of the first frame and $d_0$ the reference depth in scene units (median one). A reconstruction larger by $\lambda$ scales $\tilde d_0$ and the translations by $\lambda$ and $\sigma$ by $1/\lambda$, so the result is independent of ViPE's scale and of the size of the scene, and any error in the magnitude of the motion remains in the score. The plan is the trajectory estimated by ViPE on the real recording, in the same frame and unit, so the recording itself has zero error and the score compares two ViPE trajectories.

\paragraph{Consistency checks.} A video is rejected if ViPE's poses are not valid rigid transformations, if fewer than 256 pixels or $20\%$ of the first frame have a usable depth ratio, or if the ratios $d_0/\tilde d_0$ are too spread for a single scale (90th over 10th percentile above $4$). Pixels at which ViPE's inverse depth reaches its clamping value are excluded. All runs of a scene use the same reference depth, intrinsics, and checks. These checks belong to the offline evaluation and are separate from Re-Aim's validity check during generation; the few exceptions are listed in Sec.~\ref{sec:supp_full}. WorldScore's camera-control score, which fits a scale before comparison, also increases with Re-Aim on all eight models (Sec.~\ref{sec:supp_worldscore}), so the improvement does not depend on our unaligned evaluation; only its magnitude does.

\section{What Trajectory Alignment Hides}
\label{sec:supp_align}

\begin{figure}[t]
  \centering
  \includegraphics[width=\linewidth]{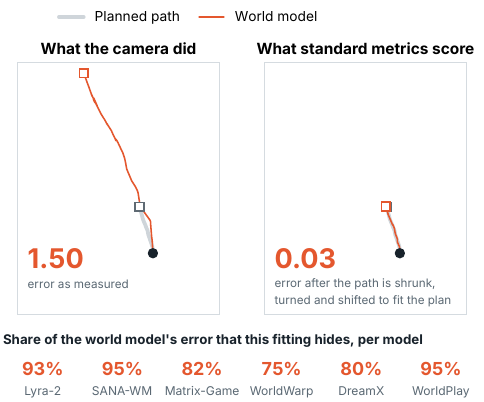}
  \caption{\textbf{Why standard metrics miss the error.} Left: SANA-WM without feedback moves the camera several times too far (both panels share the same scale; squares mark the path ends). Right: after the trajectory is scaled, rotated, and translated to best fit the plan, the error almost vanishes. Bottom: fraction of each model's error removed by this alignment.}
  \label{fig:hidden}
\end{figure}

Standard metrics scale, rotate, and translate the estimated trajectory to best fit the plan before measuring the error. In the video of Fig.~\ref{fig:hidden}, the camera travels several times too far, yet its error almost vanishes after the fit. Across all scenes, this alignment removes $75\%$ of the position error of the world model on WorldWarp and up to $95\%$ on SANA-WM and HY-WorldPlay. The drift is also not a matter of scale alone: DreamX-World travels $0.97$ times the planned length without feedback, yet its mean position error is $0.229$, and Re-Aim reduces it by about three times (Table~\ref{tab:main_full}).

\paragraph{Calibration with generation.} The calibration experiment of the paper (Table~2 there) uses the first 20 DL3DV scenes and reports medians over scenes. \emph{Prefix calibration} measures the camera over the first frames of the rollout (48 of 480 for SANA-WM, 44 for HY-WorldPlay, 80 for Lyra-2) with the same pose estimator, estimates the gain $\hat g$ as in Eq.~(5) of the paper, and freezes it; the remaining planned motion is divided by it, \eg, $\mathbf c_j=\mathbf p_q+(\mathbf p_j-\mathbf p_q)/\hat g$ for $j>q$, where $q$ is the last frame of the prefix, and generated without further measurement. \emph{Full-run calibration} fits, after the complete rollout of the world model, the constant $k$ that best maps its measured path onto the plan (least squares over all frames) and generates a new rollout with $\mathbf c_j=\mathbf p_0+k\,(\mathbf p_j-\mathbf p_0)$ and the planned rotations. Re-Aim uses the same scenes, initial frames, and seeds.

Both calibrations reduce the error of the world model, which confirms that scale contributes to it, but remain far less accurate than Re-Aim. On SANA-WM and HY-WorldPlay, Re-Aim has a lower position error than either calibration on every tested scene. On SANA-WM, prefix calibration and Re-Aim produce similar path lengths ($1.52$ and $1.54$ times the plan), yet calibration retains about five times the median error of Re-Aim, so matching the distance traveled is not sufficient. On Lyra-2, full-run calibration comes closest but retains about twice the median error of Re-Aim. LPIPS to the recording is lowest with Re-Aim on all three models.

\section{Ablation of the Gain Estimator}
\label{sec:supp_ablation}

Eq.~(5) of the paper projects the measured motion onto the commanded direction, since the gain describes how the model scales a command; this reduces the sensitivity to lateral jitter, and zero-mean noise along the command can cancel over chunks. A path-length ratio instead counts every fluctuation of the estimate as motion and tends to overestimate the gain. Accumulating the displacements over all chunks weights each chunk by its commanded motion and avoids unreliable per-chunk ratios when the commanded motion is small, without a temporal window or a minimum-motion threshold.

We compare estimators on the six development scenes per model: on Lyra-2 and SANA-WM, whose corrections overshoot without gain compensation (shaded in Table~3 of the paper), and on the other four DL3DV models for robustness. All four estimators of Table~\ref{tab:rules} lower the error on Lyra-2 and SANA-WM substantially, which confirms that the overshoot stems from the motion gain; the estimator of Re-Aim is the best on SANA-WM and on par with the best on Lyra-2.

\begin{table}[!tbp]
  \centering\small\setlength{\tabcolsep}{5pt}
  \begin{tabular}{@{}lcc@{}}
  \toprule
  Gain estimator & Lyra-2 & SANA-WM \\
  \midrule
  Path-length ratio, translation only & \good{0.27} & \good{0.43} \\
  Path-length ratio & \good{0.38}$^*$ & \good{0.47} \\
  Projected ratio, not rectified & \good{0.26} & \good{0.47} \\
  \oc Projected ratio, rectified (Re-Aim) & \oc \good{0.26} & \oc \good{\textbf{0.36}} \\
  \bottomrule
  \end{tabular}
  \caption{\textbf{Gain estimators on the two models whose corrections overshoot.} Median over the six development scenes ($^*$: four) of the position error with the given estimator divided by that without gain compensation; values below 1 mean that gain compensation helps. \emph{Path-length ratio}: length of the measured path over that of the commanded path. \emph{Projected ratio}: Eq.~(5) of the paper. \emph{Translation only}: no rotation gain. \emph{Rectified}: bounded below by one.}
  \label{tab:rules}
\end{table}

\paragraph{Effect of rectification.} On the other four models, the unrectified estimate can fall below one, and dividing by it enlarges the commands. It was run on seven development model--scene pairs of these models before rectification was added, and not afterwards. Table~\ref{tab:rect} reports all seven runs next to Re-Aim on the same scene, initial frame, and seed. In six of them, the unrectified gain falls below $0.06$ and the error is $1.5$ to $12$ times that of Re-Aim; in the seventh, the gain stays above $0.4$ and both errors are similar. Without rectification, the translation-only path-length estimator also has median error ratios of $0.90$ on Matrix-Game~3.5, $1.16$ on WorldWarp (five scenes), $1.71$ on DreamX-World, and $1.69$ on HY-WorldPlay, whereas the rectified estimator of Re-Aim stays at $1.01$, $1.00$, $1.01$, and $0.93$, \ie, at the level of Re-Aim without gain compensation. A windowed estimator whose window, minimum motion, and clipping were tuned per model performed no better than the untuned sums of Eq.~(5) on the two models it was tuned for.

\begin{table}[!tbp]
  \centering\footnotesize\setlength{\tabcolsep}{3pt}
  \begin{tabular}{@{}llccc@{}}
  \toprule
   & & Smallest & \multicolumn{2}{c}{Position error} \\
  \cmidrule(l){4-5}
   & & gain, not & not & \\
  Model & Scene & rectified & rectified & Re-Aim \\
  \midrule
  Matrix-Game 3.5 & \texttt{0238de14} & $<0.01$ & 0.117 & \textbf{0.043} \\
  Matrix-Game 3.5 & \texttt{18ae5d38} & 0.42 & \textbf{0.018} & 0.020 \\
  WorldWarp & \texttt{18ae5d38} & $<0.01$ & 0.438 & \textbf{0.196} \\
  DreamX-World & \texttt{0238de14} & $<0.01$ & 0.282 & \textbf{0.038} \\
  DreamX-World & \texttt{18ae5d38} & 0.04 & 0.710 & \textbf{0.059} \\
  HY-WorldPlay & \texttt{18ae5d38} & 0.05 & 0.058 & \textbf{0.037} \\
  HY-WorldPlay & \texttt{309a93c9} & $<0.01$ & 0.155 & \textbf{0.046} \\
  \bottomrule
  \end{tabular}
  \caption{\textbf{Effect of rectification, matched runs.} All runs of the unrectified projected ratio, each next to Re-Aim (rectified) on the same scene, initial frame, and seed. \emph{Smallest gain}: smallest translation gain of the unrectified run; Re-Aim never uses a gain below one. Near-zero gains amplify the requested motion and raise the error in six of the seven runs.}
  \label{tab:rect}
\end{table}

\section{Additional Quantitative Results}
\label{sec:supp_full}
\label{sec:supp_results}

Table~\ref{tab:main_full} extends Table~1 of the paper with the error at the last frame and the ratio between the realized and the planned path length.

\paragraph{Exceptions.} To retain all 312 DL3DV model--scene pairs and all RealEstate10K clips, two checks were relaxed for a few scenes, always for all runs of the scene (for VMem, the world model and the memory-update variant). Neither concerns Re-Aim's validity check, whose thresholds are the same for all models and scenes. First, in six DL3DV model--scene pairs (scene \texttt{924228bf} on SANA-WM, Matrix-Game~3.5, DreamX-World, and HY-WorldPlay; \texttt{887529ad} on DreamX-World; \texttt{fae2d0d5} on WorldWarp) and in two RealEstate10K clips of Voyager and VMem, the depth ratios $d_0/\tilde d_0$ of at least one run exceeded the spread limit of the evaluation, with a 90th-to-10th-percentile ratio between $4.0$ and $9.0$. For these scenes, the spread limit was lifted, and the scale is the same median ratio $\sigma$ as for all other videos; the coverage requirement was kept and met by every run. Second, our WorldWarp adapter accepts a chunk only if the frame shared with the previous chunk differs by at most $8/255$ in mean absolute RGB value after re-encoding. In seven WorldWarp scenes, this difference was between $8.1/255$ and $10.7/255$ in all three runs, which were therefore all generated with a threshold of $24/255$.

\begin{table*}[!tp]
  \centering\small\setlength{\tabcolsep}{4.5pt}
  \begin{tabular}{@{}llccccccc@{}}
  \toprule
   & & \multicolumn{2}{c}{Position error $\downarrow$} & \multicolumn{2}{c}{Rotation error ($^\circ$) $\downarrow$} & \multicolumn{2}{c}{Appearance} & Path/plan \\
  \cmidrule(lr){3-4}\cmidrule(lr){5-6}\cmidrule(lr){7-8}
  Model & Method & mean & end & mean & end & LPIPS $\downarrow$ & DINO $\uparrow$ & $\rightarrow 1$ \\
  \midrule
  Lyra-2 & World model & 0.083 & 0.208 & 0.28 & 0.58 & 0.355 & 0.928 & 1.18 \\
  {\footnotesize $n=52$} & w/o gain comp. & 0.029 & 0.060 & \textbf{0.26} & \textbf{0.51} & 0.302 & 0.937 & 1.12 \\
   & Re-Aim & \textbf{0.017} & \textbf{0.031} & 0.29 & 0.53 & \textbf{0.279} & \textbf{0.942} & \textbf{0.99} \\
  \midrule
  SANA-WM & World model & 1.032 & 1.856 & 11.94 & 25.26 & 0.666 & 0.694 & 3.98 \\
  {\footnotesize $n=52$} & w/o gain comp. & 0.142 & 0.275 & 3.36 & 7.39 & 0.620 & 0.777 & 5.60 \\
   & Re-Aim & \textbf{0.056} & \textbf{0.133} & \textbf{2.20} & \textbf{4.92} & \textbf{0.534} & \textbf{0.846} & \textbf{1.52} \\
  \midrule
  Matrix-Game 3.5 & World model & 0.157 & 0.351 & 3.54 & 7.02 & 0.558 & 0.798 & \textbf{1.12} \\
  {\footnotesize $n=52$} & w/o gain comp. & \textbf{0.039} & \textbf{0.175} & \textbf{0.66} & 1.53 & \textbf{0.467} & 0.834 & 1.14 \\
   & Re-Aim & 0.046 & 0.218 & 0.72 & \textbf{1.39} & 0.469 & \textbf{0.835} & 1.17 \\
  \midrule
  WorldWarp & World model & 0.263 & 0.577 & 11.11 & 26.51 & 0.503 & \textbf{0.880} & 0.46 \\
  {\footnotesize $n=52$} & w/o gain comp. & 0.202 & 0.444 & 10.30 & 27.02 & 0.482 & 0.864 & \textbf{0.72} \\
   & Re-Aim & \textbf{0.190} & \textbf{0.398} & \textbf{9.20} & \textbf{22.09} & \textbf{0.481} & 0.874 & 0.70 \\
  \midrule
  DreamX-World & World model & 0.229 & 0.502 & 9.55 & 21.15 & 0.619 & 0.794 & \textbf{0.97} \\
  {\footnotesize $n=52$} & w/o gain comp. & \textbf{0.069} & \textbf{0.120} & \textbf{2.71} & \textbf{5.11} & \textbf{0.547} & 0.817 & 1.59 \\
   & Re-Aim & 0.078 & 0.133 & 2.75 & 5.13 & 0.548 & \textbf{0.820} & 1.52 \\
  \midrule
  HY-WorldPlay & World model & 1.066 & 2.023 & 16.49 & 28.51 & 0.694 & 0.570 & 3.51 \\
  {\footnotesize $n=52$} & w/o gain comp. & \textbf{0.046} & \textbf{0.076} & \textbf{2.54} & 3.96 & \textbf{0.520} & \textbf{0.855} & 1.91 \\
   & Re-Aim & 0.060 & 0.078 & 2.77 & \textbf{3.94} & 0.534 & 0.851 & \textbf{1.78} \\
  \midrule
  Voyager & World model & 0.065 & 0.173 & 1.35 & 2.73 & 0.563 & 0.667 & \textbf{1.01} \\
  {\footnotesize $n=30$} & w/o gain comp. & 0.071 & 0.176 & 1.40 & 2.96 & \textbf{0.562} & \textbf{0.669} & 1.02 \\
   & Re-Aim & \textbf{0.060} & \textbf{0.128} & \textbf{1.28} & \textbf{2.40} & 0.563 & 0.656 & 1.03 \\
  \midrule
  VMem & World model & 1.187 & 1.474 & 39.57 & 58.19 & 0.840 & 0.134 & \textbf{9.81} \\
  {\footnotesize $n=30$} & Re-Aim$^\dagger$ & \textbf{0.478} & \textbf{1.011} & \textbf{14.42} & \textbf{35.01} & \textbf{0.696} & \textbf{0.468} & 12.89 \\
  \bottomrule
  \end{tabular}
    \caption{\textbf{Full camera-tracking and reference-view results.} We compare the world model, Re-Aim without gain compensation (\emph{w/o gain comp.}, $g_t=h_t=1$), and Re-Aim on the same $n$ scenes (DL3DV: 480 frames; Voyager and VMem: RealEstate10K, 240 frames). The mean errors, LPIPS, and DINO similarity are those of Table~1 of the paper; \emph{end}: value at the last frame. \emph{Path/plan}: length of the realized over that of the planned camera path; above $1$, the camera traveled too far. Bold: best run per model. $\dagger$: memory-update variant of VMem; the gain ablation does not apply to it.}
  \label{tab:main_full}
\end{table*}

\paragraph{Gain estimates during the rollout.} Re-Aim uses the same gain estimator for all models and scenes, without any tuning (Eq.~\eqref{eq:supp_gain}); what differs between rollouts is only how far the generator actually moves, which the estimator measures. On Lyra-2, the estimated translation gain rises above one, \ie, the generator moves farther than commanded and gain compensation becomes active, at some point in 36 of the 52 scenes and is still above one at the end in 33, with a median final value of $1.12$ and a maximum of $2.63$. In the remaining scenes, it stays at one, and Re-Aim corrects the camera by re-aiming alone. Scenes in which the generator overshoots more also benefit more from gain compensation (Spearman $\rho=-0.79$ over the 52 scenes between the estimated gain and the ratio of the errors with and without gain compensation). Because this response cannot be known before generation, the gain is measured throughout the rollout: freezing it after the first 44 to 80 frames and generating the rest without feedback leaves $3$ to $11$ times the median error of Re-Aim (prefix calibration, Table~2 of the paper).

\paragraph{Statistical significance.} A two-sided sign test over the changed scenes of Table~3 of the paper shows that the improvement from gain compensation on Lyra-2 and SANA-WM is highly significant ($p<0.001$ for both; 26 better \vs\ 5 worse and 44 \vs\ 3). Over all 52 scenes, the median reduction of the position error is $21\%$ and $58\%$.

\paragraph{VMem.} VMem normalizes the translations of every call separately, so a command does not keep a fixed motion scale across calls, and it stores each frame under its commanded pose, fits the point maps of its memory with these poses, and retrieves views for the next call based on the commanded targets. Correcting only the commands is therefore not sufficient (Table~\ref{tab:vmem_pilot}). In the memory-update variant, we estimate the poses of the four new frames after each call and store them in place of the commanded poses; since the memory then holds the actual poses, the target path is supplied directly, $C^*_{t+i}=\tilde T_i$, without the gain operator, so the gain ablation does not apply. This variant lowers the error on every pilot clip and the mean error over all 30 clips from $1.187$ to $0.478$ (Table~\ref{tab:main_full}), although its realized path remains longer than the plan (Sec.~4.3 of the paper). We follow the navigation demo of the released code: four context and four new frames per call at $576\times576$, $50$ sampling steps, and guidance scale $3$. Four minor patches, identical for all runs, prevent the code from stopping on long trajectories, \eg, when the memory returns fewer than four views.

\begin{table}[!tbp]
  \centering\small\setlength{\tabcolsep}{5pt}
  \begin{tabular}{@{}lccc@{}}
  \toprule
   & & \multicolumn{2}{c}{Feedback} \\
  \cmidrule(l){3-4}
  Clip & World model & commands only & with memory$^\dagger$ \\
  \midrule
  \texttt{6558c5f1} & 2.904 / 14.5 & 5.953 / 76.8 & \textbf{0.120} / \textbf{0.4} \\
  \texttt{436a235e} & 0.441 / 15.6 & 1.877 / 103.8 & \textbf{0.184} / \textbf{2.4} \\
  \texttt{68a17cc5} & 0.603 / 10.3 & 0.750 / 28.0 & \textbf{0.278} / \textbf{2.3} \\
  \texttt{ed9cff66} & 0.840 / 18.8 & 3.701 / 45.9 & \textbf{0.516} / \textbf{1.8} \\
  \midrule
  Mean & 1.197 / 14.8 & 3.070 / 63.6 & \textbf{0.275} / \textbf{1.7} \\
  \bottomrule
  \end{tabular}
  \caption{\textbf{VMem pilot} on four RealEstate10K clips with 160 frames. Each cell: mean position error / mean rotation error in degrees. \emph{Commands only}: command feedback as for the other models. \emph{With memory}$^\dagger$: the memory-update variant. Only feedback through the memory lowers the error.}
  \label{tab:vmem_pilot}
\end{table}

\section{Computational Cost}
\label{sec:supp_cost}

\begin{table*}[!tp]
  \centering\small\setlength{\tabcolsep}{5pt}
  \begin{tabular}{@{}llcccccccc@{}}
  \toprule
   & \multicolumn{3}{c}{Runs of Table~4 of the paper} & \multicolumn{6}{c}{One scene, GPU to itself} \\
  \cmidrule(lr){2-4}\cmidrule(l){5-10}
   & & & Measurements & & \multicolumn{2}{c}{Minutes} & \multicolumn{3}{c}{Peak GPU memory (GiB)} \\
  \cmidrule(lr){6-7}\cmidrule(l){8-10}
  Model & GPU & Clips & number\,/\,seconds & GPU & model & with Re-Aim & model & measurement & both \\
  \midrule
  Lyra-2 & 5090 & 52 & 5\,/\,9 & 5090 & 15.3 & 15.2 & 29.3 & 13.2 & 30.1 \\
  SANA-WM & H200* & 51 & 19\,/\,67 & H200 & 20.7 & 20.5 & 23.8 & 13.3 & 23.8 \\
  Matrix-Game 3.5 & 5090 & 52 & 41\,/\,60 & 5090 & 14.6 & 15.9 & 29.0 & 12.6 & 29.7 \\
  WorldWarp & 5090 & 24 & 5\,/\,9 & 5090 & 18.2 & 18.2 & 17.9 & 13.4 & 20.4 \\
  DreamX-World & H200* & 52 & 40\,/\,119 & 5090 & 32.4 & 32.4 & 29.4 & 12.6 & 30.2 \\
  HY-WorldPlay & H200* & 52 & 30\,/\,85 & H200 & 10.7 & 12.3 & 39.4 & 12.2 & 40.1 \\
  Voyager & H200 & 20 & 5\,/\,7 & H200 & 65.6 & 66.2 & 59.6 & 12.2 & 71.8 \\
  VMem$^\dagger$ & 5090 & 23 & 59\,/\,-- & 5090 & 52.5 & 63.3 & 30.3 & -- & 30.5 \\
  \bottomrule
  \end{tabular}
    \caption{\textbf{Computational cost in detail.} \emph{Left}, the runs behind Table~4 of the paper: GPU ($*$: shared with other jobs), number of clips for which both runs were timed, and number of pose measurements per video with their total time. \emph{Right}, one scene with exclusive GPU access (RealEstate10K clip \texttt{2e2ad99d} for Voyager and VMem): runtime without (\emph{model}) and with Re-Aim, and peak GPU memory of the generator, the pose estimator, and both together; single runs. VMem measures inside its own process (--). $\dagger$: memory-update variant.}
  \label{tab:cost_full}
\end{table*}

Table~\ref{tab:cost_full} details where the runtimes of Table~4 of the paper were measured; these are medians over the clips for which both runs exist. Lyra-2, Matrix-Game~3.5, WorldWarp, and VMem were timed on a single RTX~5090 running one job at a time, Voyager on an H200 with one job per GPU, and SANA-WM, DreamX-World, and HY-WorldPlay on shared H200 GPUs, so their timings include some overhead from sharing; the $43.3\%$ listed for HY-WorldPlay in Table~4 of the paper may partly reflect such contention. In isolation, the pose estimator requires $1.43$\,s and $14.8$\,GiB per call.

In a controlled test on one scene with exclusive GPU access (RTX~5090 with $32$\,GiB; H200 for SANA-WM, HY-WorldPlay, and Voyager, which do not fit), Re-Aim increases the runtime of the six DL3DV models by less than $15\%$ (at most on HY-WorldPlay, from $10.7$ to $12.3$ minutes) and their peak memory by at most $2.5$\,GiB. Voyager runs $1\%$ longer, but keeps its model on the GPU during the measurement, so its peak memory is the sum of both ($71.8$\,GiB). VMem measures the camera inside its own process, so its memory barely changes, and its 59 measurements add $21\%$ to the runtime. Each cell is a single run, so these values are indicative. Memory is the peak of each process, sampled every second; ``both'' is the maximum while Re-Aim runs, far below the sum because generator and estimator do not peak at the same time.

\section{WorldScore Evaluation}
\label{sec:supp_worldscore}

LPIPS and DINO similarity compare the frames with the recording and thus reflect both viewpoint and appearance. To assess the frames without reference, we evaluate the same videos (all DL3DV scenes and RealEstate10K clips, without new generation) with WorldScore's code~\cite{worldscore2025}: 3D, photometric, and style consistency, subjective quality, and content alignment. Camera control uses WorldScore's formula on the ViPE trajectories and fits a scale first. All aspects lie between 0 and 1, higher is better. We do not compute object control, which requires WorldScore's annotations, and content alignment is $0.846$ for most models, so the overall score of Table~1 of the paper is the mean of the other five aspects. These values are not comparable with the WorldScore leaderboard.

The overall score increases on five of the six DL3DV models, mostly through camera control, which improves on every model even though it removes the scale first (Table~\ref{tab:wscamera}); on Lyra-2 and SANA-WM, the overshoot removed by gain compensation is also visible in this aligned metric. Voyager, which already follows its plan, stays stable, and the overall score of VMem rises from $0.07$ to $0.19$, mostly through style consistency. The image aspects improve most on SANA-WM and HY-WorldPlay, which drift farthest without feedback: photometric consistency rises from $0.61$ to $0.86$ and from $0.76$ to $0.91$, and subjective quality improves on both. As discussed in the paper, 3D consistency decreases on four of the six DL3DV models.

\begin{table}[!tbp]
  \centering\small
  \setlength{\tabcolsep}{3.5pt}
  \begin{tabular}{@{}lcccc@{}}
  \toprule
  Model & $n$ & World model & w/o gain comp. & Re-Aim \\
  \midrule
  Lyra-2 & 52 & 0.958 & 0.937 & \textbf{0.963} \\
  SANA-WM & 52 & 0.346 & 0.466 & \textbf{0.772} \\
  Matrix-Game 3.5 & 52 & 0.470 & \textbf{0.843} & 0.837 \\
  WorldWarp & 52 & 0.256 & 0.329 & \textbf{0.340} \\
  DreamX-World & 52 & 0.103 & \textbf{0.709} & 0.677 \\
  HY-WorldPlay & 52 & 0.095 & \textbf{0.776} & 0.731 \\
  Voyager & 30 & 0.840 & 0.826 & \textbf{0.844} \\
  VMem$^\dagger$ & 30 & 0.000 & -- & \textbf{0.052} \\
  \bottomrule
  \end{tabular}
  \caption{\textbf{WorldScore camera control} for all runs (0 to 1, higher is better), which fits a scale before comparison. Re-Aim improves it on every model. $\dagger$: memory-update variant; the gain ablation does not apply (--).}
  \label{tab:wscamera}
\end{table}

\section{Failure Cases}
\label{sec:supp_fail}

\begin{figure}[!tbp]
  \centering
  \includegraphics[width=\linewidth]{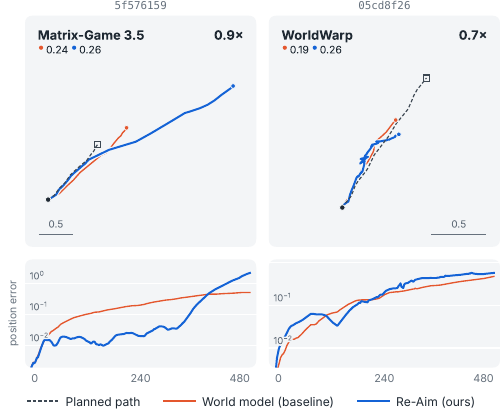}
  \caption{\textbf{Failure cases.} \emph{Top}: camera paths seen from above; dashed: plan, from the black dot to the open square; orange: world model (baseline); blue: Re-Aim (ours); the bar gives the scale in scene units. The numbers are the mean position errors and their ratio (below $1\times$: Re-Aim is worse). \emph{Bottom}: position error at every frame (log scale).}
  \label{fig:traj_cases}
\end{figure}

Fig.~\ref{fig:traj_cases} shows two scenes in which Re-Aim does not lower the error. In Matrix-Game~3.5 scene \texttt{5f576159}, Re-Aim keeps the camera close to the plan until about frame 330, with an error about ten times below that of the world model, and then overshoots the planned end (frames in Fig.~\ref{fig:frames_mgFail}), consistent with an inaccurate pose estimate, on which both re-aiming and the gain estimate depend. In WorldWarp scene \texttt{05cd8f26}, the generator stops short of the plan under all tested commands.

\newcommand{\framesheet}[3]{%
\begin{figure*}[!tp]
  \centering
  \includegraphics[width=\linewidth]{figs/fig_frames2_#1}
  \caption{#2}
  \label{fig:frames_#3}
\end{figure*}}
\framesheet{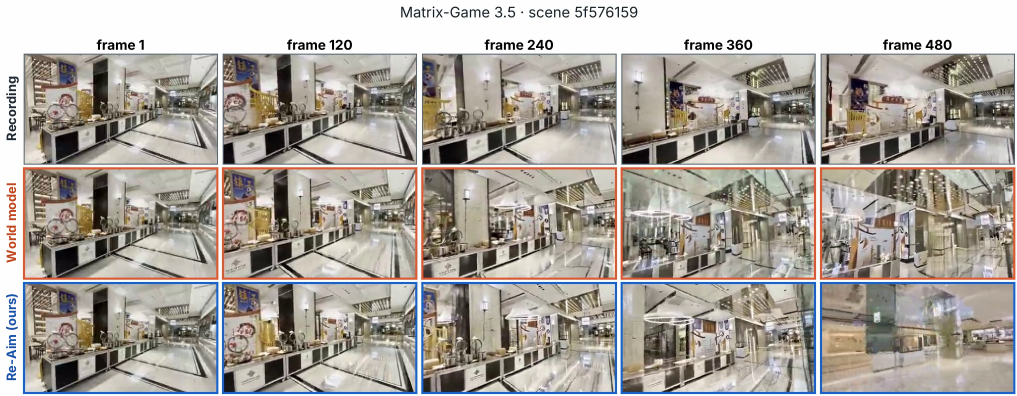}{\textbf{Failure case: Matrix-Game 3.5, scene \texttt{5f576159}.} Rows as in Fig.~\ref{fig:frames_lyraA}. Mean position error: $0.238$ (world model) and $0.263$ (Re-Aim). Re-Aim follows the recording until about frame 330 and then overshoots the planned end.}{mgFail}

\section{Additional Qualitative Results}
\label{sec:supp_qual}

\begin{figure*}[!tp]
  \centering
  \includegraphics[width=\linewidth]{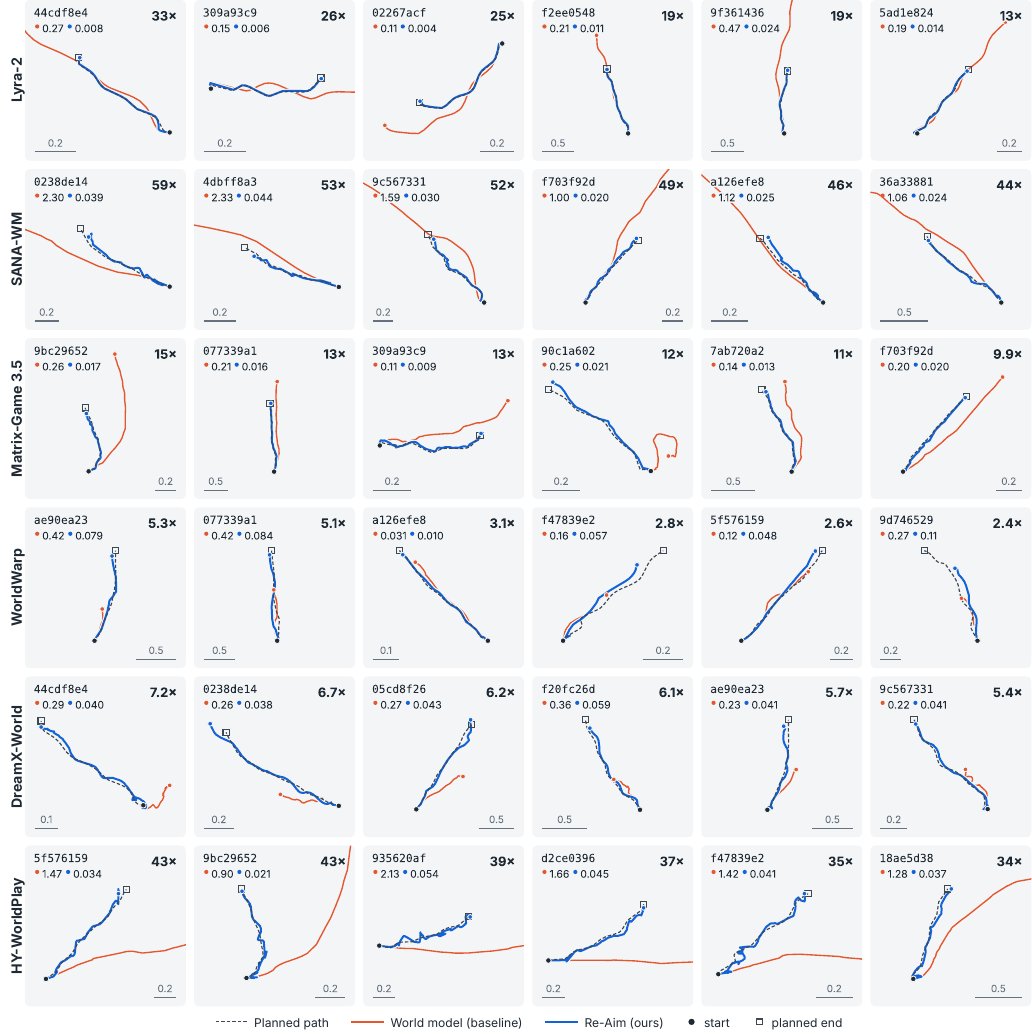}
  \caption{\textbf{Six scenes per model, seen from above.} Rows: models; panels: scenes (identifier at the top left). Dashed: plan, from the black dot to the open square; orange: world model (baseline); blue: Re-Aim (ours); the bar gives the scale in scene units. The numbers are the mean position errors, and the factor at the top right is how many times Re-Aim lowers the error. Without feedback, the camera leaves the plan, travels too far, or turns away; with Re-Aim, it follows the plan to its end.}
  \label{fig:gallery}
\end{figure*}

\begin{figure*}[!tp]
  \centering
  \includegraphics[width=\linewidth]{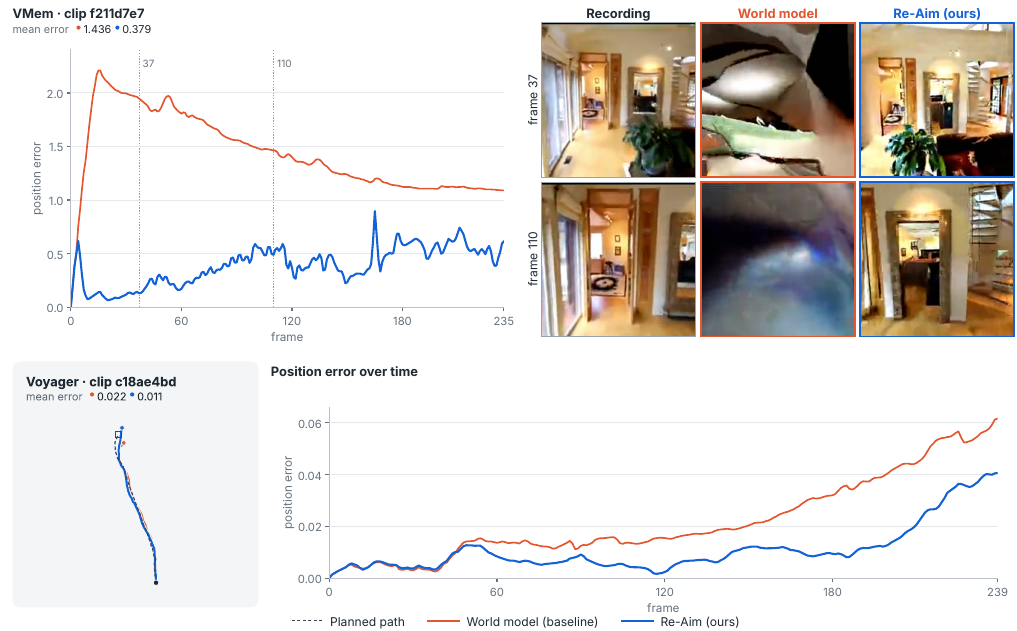}
  \caption{\textbf{RealEstate10K: VMem, clip \texttt{f211d7e7}, and Voyager, clip \texttt{c18ae4bd}.} Orange: world model (baseline); blue: Re-Aim (ours; memory-update variant for VMem). Curves: position error at every frame in scene units; the numbers are the mean errors. \emph{Top}: without feedback, the camera of VMem leaves the plan within the first 20 frames and the view turns into close-ups that no longer show the room (frames 37 and 110, dotted lines); with Re-Aim, the view stays close to the recording, cropped here to VMem's square format. The error of Re-Aim varies from call to call, as VMem generates four frames per call. \emph{Bottom}: Voyager follows the plan closely already without feedback, so both paths nearly coincide with the plan; Re-Aim halves the small remaining drift. Both clips are among those with the largest improvement; over all 30 clips, the mean error changes from $1.187$ to $0.478$ (VMem) and from $0.065$ to $0.060$ (Voyager). Downscaled previews.}
  \label{fig:re10k}
\end{figure*}

Fig.~\ref{fig:gallery} shows six scenes with large improvements for each DL3DV model, Figs.~\ref{fig:frames_lyraA}--\ref{fig:frames_wwhy} show frames of one scene per model, and Fig.~\ref{fig:re10k} one clip for each RealEstate10K model. In all figures, the world model (baseline) and Re-Aim (ours) start from the same initial frame and seed and differ only in the camera inputs. The generated content is not expected to match the recording pixel by pixel.

\framesheet{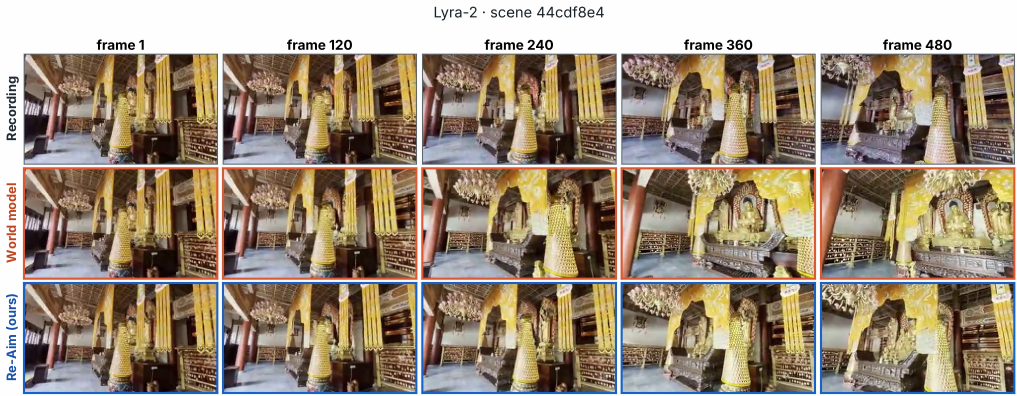}{\textbf{Lyra-2, scene \texttt{44cdf8e4}.} Rows: the DL3DV recording from which the plan was taken, which shows what the camera should see; the world model (baseline); and Re-Aim (ours). Mean position error: $0.266$ (world model) and $0.008$ (Re-Aim). Without feedback, the viewpoint departs from the recording from frame 240 on; Re-Aim keeps it close through frame 480.}{lyraA}
\framesheet{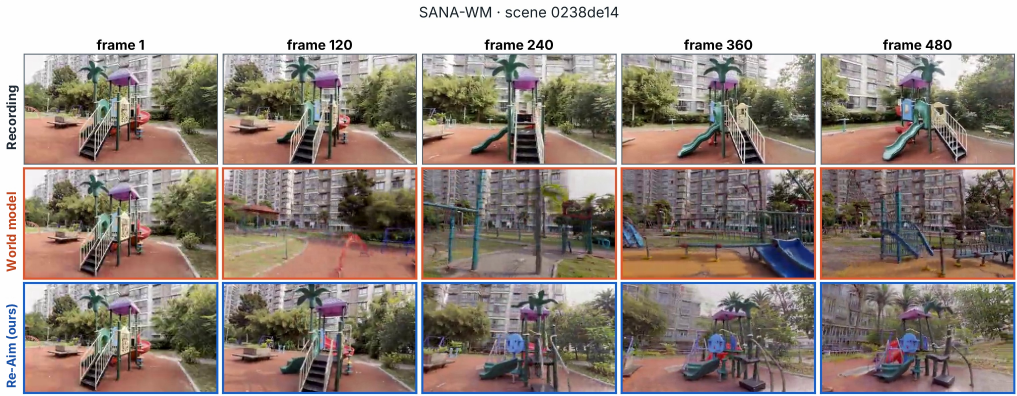}{\textbf{SANA-WM, scene \texttt{0238de14}.} Rows as in Fig.~\ref{fig:frames_lyraA}. Mean position error: $2.295$ (world model) and $0.039$ (Re-Aim). Without feedback, the camera leaves the playground; with Re-Aim, the playground stays in view as in the recording.}{sanaA}
\framesheet{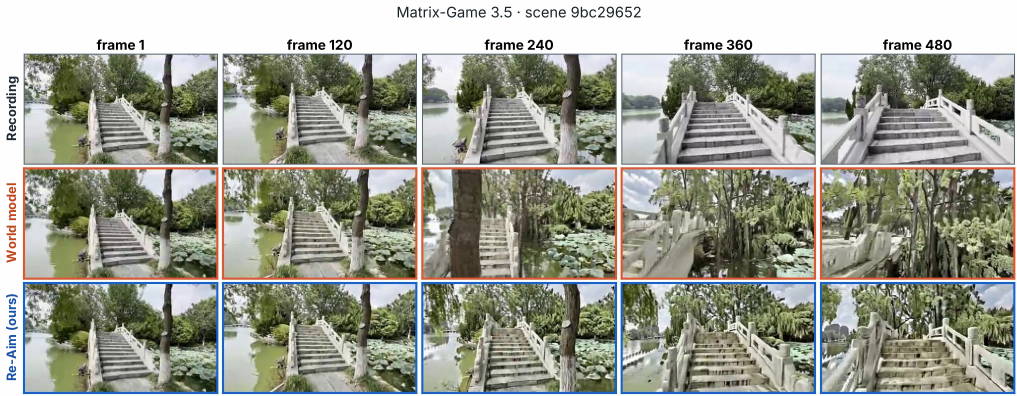}{\textbf{Matrix-Game 3.5, scene \texttt{9bc29652}.} Rows as in Fig.~\ref{fig:frames_lyraA}. Mean position error: $0.261$ (world model) and $0.017$ (Re-Aim). Without feedback, the camera turns away from the staircase; with Re-Aim, it climbs the staircase as in the recording.}{mgA}
\framesheet{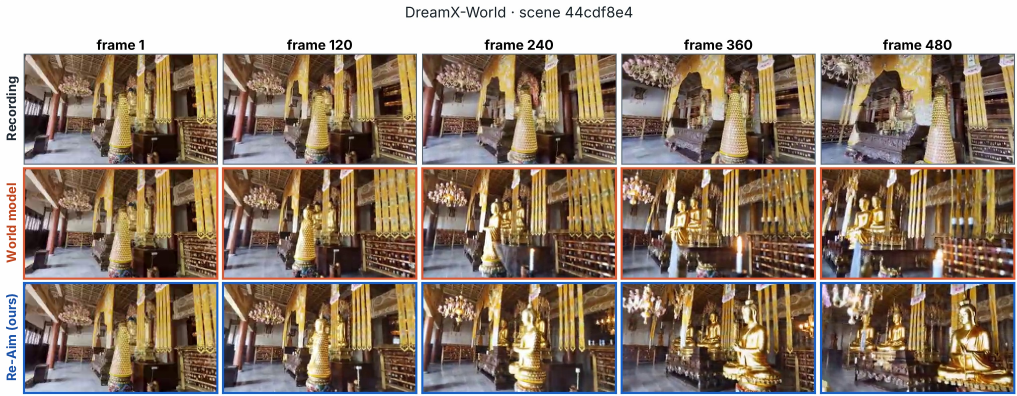}{\textbf{DreamX-World, scene \texttt{44cdf8e4}.} Rows as in Fig.~\ref{fig:frames_lyraA}. Mean position error: $0.287$ (world model) and $0.040$ (Re-Aim).}{dxA}
\framesheet{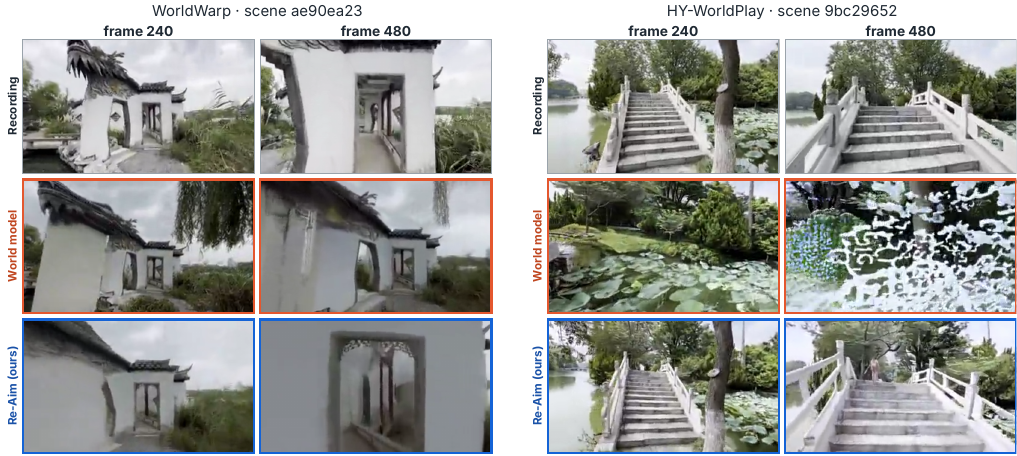}{\textbf{WorldWarp, scene \texttt{ae90ea23}, and HY-WorldPlay, scene \texttt{9bc29652}}, frames 240 and 480. Rows as in Fig.~\ref{fig:frames_lyraA}. Mean position error: $0.415$ and $0.902$ (world model), $0.079$ and $0.021$ (Re-Aim). Downscaled previews.}{wwhy}

\renewcommand{\refname}{Supplementary References}
\clearpage
{\small\raggedbottom
\bibliographystyle{ieeenat_fullname}
\bibliography{main}
\clearpage}

\end{document}